\documentclass[dvipsnames]{article}
\usepackage{colm2024_conference}
\usepackage{amsmath,booktabs,graphicx,caption,placeins}
\usepackage[skins]{tcolorbox}
\usepackage{newtxtext,newtxmath}

\definecolor{omInk}{HTML}{263A55}
\definecolor{omMuted}{HTML}{566980}
\definecolor{omBlue}{HTML}{174EAB}
\newcommand{\omTableStyle}[1][1.23]{%
  \small\setlength{\tabcolsep}{3pt}\renewcommand{\arraystretch}{#1}%
  \setlength{\heavyrulewidth}{.75pt}\setlength{\lightrulewidth}{.38pt}%
  \setlength{\cmidrulewidth}{.33pt}\setlength{\cmidrulekern}{4pt}}
\newcommand{\omCol}[1]{\textcolor{omInk}{\textbf{#1}}}
\newcommand{\omGroup}[1]{\textcolor{omBlue}{\textbf{#1}}}
\newcommand{\omSD}[1]{{\color{omMuted}\,{\pm}\,#1}}
\makeatletter
\newcommand{\omBand}{\noalign{%
  \begingroup\color{wenxinbg}%
  \dimen@=\dimexpr\ht\@arstrutbox+\dp\@arstrutbox\relax
  \hrule height\dimen@\vskip-\dimen@\endgroup}}
\makeatother
\newcommand{\reportauthors}{Jingbo Zhou, Huan Ma, Xinjiang Lu, Yihao Lv, Zhenghai Chen, Peixu Wang, Hua Wu, Haifeng Wang}
\hypersetup{pdftitle={OmegaLoop: Towards Scalable Deep Looping in Language Models},pdfauthor={\reportauthors}}

\newcommand{\omAffiliation}{Baidu Large Model Frontier Research Department}
\newcommand{\omEqual}{\textsuperscript{\textdagger}}
\newcommand{\omCorresponding}{\textsuperscript{*}}
\newcommand{\omEmail}[1]{\href{mailto:#1@baidu.com}{#1}}
\newcommand{\omName}[1]{\makebox[.215\linewidth][c]{#1}}
\DeclareRobustCommand{\omAuthors}{%
  \centering\color{black}
  {\fontsize{11}{14}\selectfont\mdseries
    \omName{Jingbo Zhou\omEqual}\omName{Huan Ma\omEqual}%
    \omName{Xinjiang Lu\omEqual}\omName{Yihao Lv\omEqual}\\
    \omName{Zhenghai Chen}\omName{Peixu Wang}%
    \omName{Hua Wu\omCorresponding}\omName{Haifeng Wang\omCorresponding}\par}%
  \vspace{5pt}%
  \omAffiliation\par%
  \vspace{1.5pt}%
  {\fontencoding{T1}\ttfamily\fontsize{8.25}{10}\selectfont
   \hypersetup{urlcolor=black}%
   \{\omEmail{zhoujingbo}, \omEmail{mahuan07}, \omEmail{luxinjiang}, \omEmail{lvyihao},
   \omEmail{chenzhenghai}, \omEmail{wangpeixu01}\}@baidu.com\\
   \{\omEmail{wu\_hua}, \omEmail{wanghaifeng}\}@baidu.com\par}%
  \vspace{3pt}%
  {\fontsize{8.5}{10}\selectfont\omEqual\,Equal contribution\qquad
   \omCorresponding\,Corresponding author\par}}

\title{OmegaLoop: Towards Scalable Deep Looping in Language Models}
\author{\omAuthors}
\runningtitle{OmegaLoop}
\paperdate{}

\makeatletter
\long\def\@abstract{

Looped Transformers increase the effective depth of large language models (LLMs) without adding parameters. Although prior work has shown promising results, loop depth (i.e., the number of iterations) has not yet proven to be a reliable and efficient scaling axis for LLMs. Controlled studies show that gains from additional loops diminish rapidly, whereas decoding latency grows roughly linearly with loop depth. For looping to scale efficiently, \emph{each additional loop should reliably improve accuracy without incurring excessive latency}. To address these challenges, we introduce \textbf{OmegaLoop}, a unified recipe for training looped LLMs. OmegaLoop is built on the insight that intermediate states across loops can not only lay the foundation for progressively accurate predictions, but also be reused to accelerate decoding. To support incremental refinement across loops while keeping cross-loop transitions lightweight for decoding acceleration, we propose \textbf{Cross-Loop Residual (CLR)} updates, which extend standard pre-norm residuals across loops via an identity residual stream. We complement CLR with a \textbf{Stochastic Loop Training} strategy that distributes supervision across all loop depths within each batch, encouraging monotonic accuracy gains as depth increases. Together, these techniques enable an \textbf{Aggressive Speculative Decoding (ASD)} scheme in which shallow loops serve as early verifiers to guide subsequent drafting. To further reduce decoding latency, we introduce \textbf{Shift-Residual Parallel (SRP)} decoding, which extends CLR with the token-shifting mechanism of the Parallel Loop Transformer. SRP preserves parallel efficiency while matching the prediction quality of sequential looping. We validate OmegaLoop on a mixture-of-experts (MoE) model with 4.8B total and 0.46B active parameters pretrained on 100B tokens, and justify our design choices through extensive ablation studies.
}
\makeatother

\begin{document}
\begingroup
\makeatletter
\patchcmd{\mymaketitle}{\includegraphics[height=25pt]{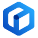}}{%
  \raisebox{-.36\height}{\includegraphics[height=19pt]{latex_files/logo/wenxin_logo.pdf}}}{}{}
\patchcmd{\mymaketitle}{\vspace{0.5em} \par {\small \textbf{Date: }\@paperdate}}{}{}{}
\patchcmd{\mymaketitle}{\vspace{1.5em}}{\vspace{.45em}}{}{}
\patchcmd{\mymaketitle}{\vspace{1.0em}}{\vspace{.7em}}{}{}
\patchcmd{\mymaketitle}{\vspace{1em}}{\vspace{.6em}}{}{}
\patchcmd{\mymaketitle}{\setstretch{1.2}}{\setstretch{1.035}}{}{}
\patchcmd{\mymaketitle}{top=0.5cm}{top=0.32cm}{}{}
\patchcmd{\mymaketitle}{bottom=0.8cm}{bottom=0.34cm}{}{}
\patchcmd{\mymaketitle}{after skip=0.7cm}{after skip=0.32cm}{}{}
\makeatother
\maketitle
\endgroup
\noindent\begin{minipage}{\linewidth}
\centering
\includegraphics[width=.92\linewidth]{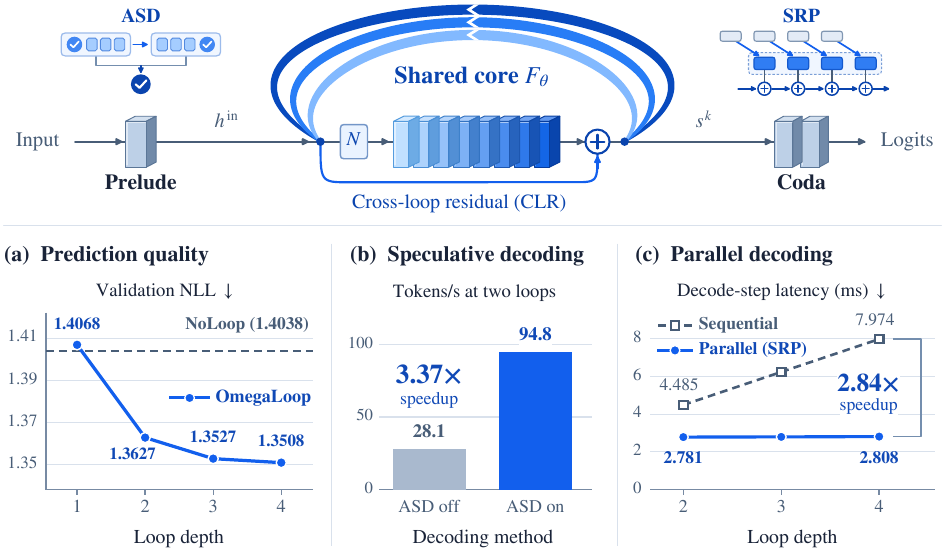}
\captionsetup{hypcap=false,font=small,skip=4pt}
\captionof{figure}{\textbf{OmegaLoop.} The blue arcs trace repeated passes through
the shared core, forming \textcolor{omBlue}{\textbf{an $\boldsymbol{\Omega}$-shaped pattern}} that gives
OmegaLoop its name. (a)~Validation NLL decreases with each additional loop. The dashed line marks the NoLoop baseline. (b)~Aggressive Speculative Decoding (ASD) checks draft blocks at shallow depth and verifies them jointly at full depth. (c)~Shift-Residual Parallel (SRP) decoding stays near 2.8\,ms per step from two to four loops (4,096-token prompt, batch size one).}
\label{fig:quality}
\end{minipage}
\clearpage

\section{Introduction}
\label{sec:introduction}

Looped Transformers increase the effective depth of large language models (LLMs) by repeatedly applying a block of weight-shared layers to an evolving hidden state \citep{dehghani2019universal,geiping2025huginn,zhu2025ouro}. This paradigm has recently been extended to mixture-of-experts (MoE) architectures, where prior studies report gains in accuracy or training efficiency over baselines \citep{gao2026loopie,wang2026smelt,he2026loom}.

Despite these advances, loop depth has yet to be established as a scaling axis for LLMs. In controlled studies, accuracy gains from additional loops diminish rapidly, and validation loss stops improving as inference depth increases \citep{prairie2026parcae}. Several recent models use just two or three passes, although they differ in what they repeat. Loopie applies each layer twice \citep{gao2026loopie}, while SMELT \citep{wang2026smelt} and GLM-5.4 \citep{zai2026glm54} run a block of layers twice. MiMiMo shares only the expert weights across its two passes \citep{zeng2026mimimo}. Inkling 2 Mini runs its middle layers three times \citep{tml2026inkling2mini}. However, each additional pass increases per-token computation at generation time. Under standard autoregressive decoding, the loops for each token run sequentially, because each pass through the shared block depends on the output of the previous one. Every additional loop therefore adds a full pass through the shared block for each generated token, and decoding latency grows roughly linearly with loop depth \citep{wu2025plt}. These observations raise a central question for scaling loop depth in LLMs:
\begin{tcolorbox}[
  width=0.94\linewidth, center,
  colback=wenxinbg, colframe=wenxinblue, boxrule=0.65pt, arc=2mm,
  boxsep=0pt, left=10pt, right=10pt, top=6pt, bottom=6pt,
  before skip=6pt, after skip=7pt, fontupper=\itshape
]
Can loop depth serve as a practical scaling axis for LLMs, allowing the LLM to improve with additional loops while maintaining low decoding latency?
\end{tcolorbox}

To answer this question, we introduce \textbf{OmegaLoop}, a unified recipe for training  looped LLMs. OmegaLoop builds on the prelude--core--coda architecture common in recent looped LLMs~\citep{geiping2025huginn, mcleish2025retrofitted, huang2026loopeddoneright, prairie2026parcae, wang2026smelt}: a prelude encodes the input once, a shared core iteratively refines the resulting hidden state across loops, and a single coda maps the state at any supported depth to a next-token prediction. 
\emph{Our key insight is that the intermediate representations of a looped LLM can serve both as a foundation for progressively accurate predictions and as a resource for accelerating decoding.}  Realizing this requires each loop to produce a hidden state that supports accurate prediction at its current depth while remaining amenable to further refinement by later loops. Guided by this insight, we jointly design the cross-loop state update and the training strategy so that prediction quality improves progressively with loop depth. We further exploit the model's recurrent structure to accelerate autoregressive generation through two techniques: speculative decoding guided by shallow-loop predictions and parallel execution across loops.

Our first design choice concerns how the hidden state evolves across loops. Prior work shows that the recurrent state can collapse or diverge during training~\citep{geiping2025huginn,prairie2026parcae,ladhak2026elr}. Decoding acceleration adds a further consideration: when loops are executed in parallel, the state update sits directly on the path linking consecutive loops, so keeping it as simple as possible avoids introducing extra overhead. We therefore propose \textbf{Cross-Loop Residual (CLR)} updates, which extend pre-norm residual connections from individual Transformer sublayers to the entire shared core. At each loop, the core reads an RMS-normalized copy of the incoming state and adds its output directly back to the unnormalized state with unit weight. The residual connection carries the incoming state forward unchanged so that each loop contributes an additive refinement, while normalization keeps the core's inputs at a consistent scale regardless of depth. Because CLR introduces no loop-dependent parameters or conditioning and uses a unit-weight additive update, every loop applies the same operation, and the state after $k$ loops is simply the prelude output plus the sum of the first $k$ core outputs. This simple additive form keeps cross-loop state transitions lightweight to facilitate decoding acceleration, while making the state after any loop both directly readable by the coda and directly refinable by later loops. Despite its simplicity, CLR achieves the lowest validation NLL across two to four loops among the state update methods we compare (Section~\ref{sec:ext-state}).

A state that later loops build upon should also yield a useful prediction if the model stops at that depth. Supervising only the final loop, however, provides no direct supervision at intermediate depths. Meanwhile, sampling a single depth per batch leaves the remaining depths unsupervised in each update and prevents individual gradient steps from jointly aligning all depths~\citep{geiping2025huginn}. We therefore propose \textbf{Stochastic Loop Training}, which randomly assigns depths at the sequence level according to a fixed per-batch distribution, ensuring that every supported depth is supervised in every step. In our setup, each global batch of 64 sequences is partitioned into 28, 16, 12, and 8 sequences at depths one through four, respectively, with the sequence-to-depth assignments randomly permuted at every step. This allocation covers all four depths in exactly 128 core passes ($28\times 1 + 16\times 2 + 12\times 3 + 8\times 4 = 128$), matching the training compute of a baseline trained at a fixed depth of two.

Beyond improving accuracy, monotonic gains across loops also enable faster decoding. Building on CLR and Stochastic Loop Training, we develop an \textbf{Aggressive Speculative Decoding (ASD)} scheme for lossless acceleration, following a framework similar to LoopMax~\citep{lu2026loopmax}. In this scheme, a lightweight drafter proposes multiple tokens in parallel, while shallow loops of the backbone serve as early verifiers to guide further drafting. We show that monotonic accuracy gains across loops play a key role in the effectiveness of this scheme. Maintaining high prediction accuracy at shallow depths promotes agreement between shallow and deeper loops, allowing the drafter to propose longer token sequences before verification at the target depth. This leads to long acceptance lengths and substantial lossless decoding speedups.

To further reduce decoding latency, we introduce \textbf{Shift-Residual Parallel (SRP) decoding}, which combines the token-shifting mechanism of the Parallel Loop Transformer (PLT) \citep{wu2025plt} with Cross-Loop Residual updates. In sequential looping, each core pass must wait for the preceding pass to finish at the same token position. SRP removes this dependency from the core computation while retaining it in the residual stream. Specifically, at position $t$, each loop constructs its core input by separately normalizing the current prelude output and the preceding loop's cached state at position $t-1$, then applying a shared learnable RMSNorm to their sum. Since all core inputs are available simultaneously, each shared Transformer layer processes all loops in a single batch. The resulting core outputs are then accumulated through same-position residual connections, so that only lightweight elementwise additions remain sequential across loops. 
This design keeps the number of serial Transformer layer calls per generated token constant as loop depth increases, while matching the prediction quality of sequential looping in our experiments.

We pretrain a 4.8B-parameter MoE model on 100B tokens, with an average of 0.46B active parameters per token. OmegaLoop achieves a validation negative log-likelihood (NLL) of 1.4068 at depth one, close to the 1.4038 of a dedicated non-looped model. \textbf{The same checkpoint consistently improves with each additional loop}, reaching NLLs of 1.3627, 1.3527, and 1.3508 at depths two, three, and four, respectively. These gains extend to downstream tasks, where the average score across five benchmarks increases from 18.91 to 19.63 and 20.06 over the same three depths. The predictive quality of shallow loops also enables efficient speculative decoding. As the target depth increases from two to four loops, ASD maintains a mean acceptance length of at least nine tokens per round, with end-to-end speedups increasing from \(3.37\times\) to \(4.41\times\) over decoding without ASD. In a separate evaluation with a 4,096-token prompt and a batch size of 1, \textbf{with SRP, doubling the loop depth from 2 to 4 increases the per-token decoding latency by less than 1\%}. At four loops, SRP achieves a \(2.84\times\) per-step speedup over sequential CLR while attaining a matching validation NLL. These results represent a step toward establishing loop depth as a practical scaling axis for LLMs, one that improves prediction quality without a proportional increase in decoding latency.

Our contributions are as follows:
\begin{itemize}
  \item \textbf{Problem formulation.} We identify two requirements for loop depth to serve as a viable scaling axis for LLMs: accuracy should improve monotonically with each additional loop, and per-token decoding latency must remain low.
  \item \textbf{Training.} We propose Cross-Loop Residual (CLR) updates and Stochastic Loop Training, which together stabilize state propagation and yield consistently better predictions with each additional loop.
  \item \textbf{Decoding.} We develop Aggressive Speculative Decoding (ASD), which leverages progressively more accurate predictions across loop depths to guide speculative drafting, and Shift-Residual Parallel (SRP) decoding, which keeps the number of serial layer calls per token constant as loops are added.
  \item \textbf{Evaluation.} We evaluate OmegaLoop on an MoE model with 4.8B total and 0.46B active parameters pretrained on 100B tokens, and substantiate our training and decoding design choices through extensive controlled ablations and module-level analyses.
\end{itemize}
\section{Methodology of OmegaLoop}
\label{sec:method}

In this section, we first introduce {OmegaLM}, the underlying language model architecture of OmegaLoop. We then describe how OmegaLoop extends OmegaLM with recurrent computation by repeatedly applying a shared core. We subsequently present {Cross-Loop Residual (CLR) updates} for progressive hidden-state refinement across loops, followed by {Stochastic Loop Training} for direct supervision across multiple loop depths within each batch.

\subsection{Model Architecture of OmegaLM}
\label{sec:omegalm}

\begin{figure}[!t]
  \centering
  \includegraphics[width=.96\linewidth]{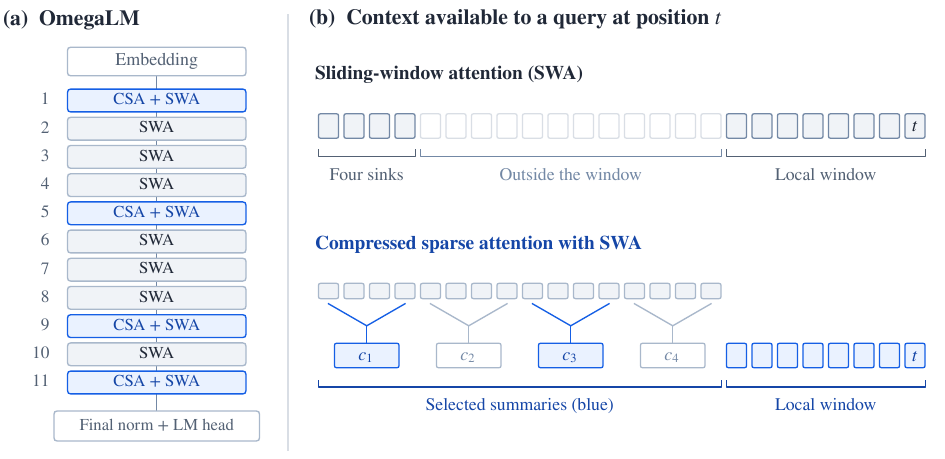}
  \caption{\textbf{A single pass through OmegaLM.} (a) Layers 1, 5, 9, and 11 combine compressed and local attention. (b) A query at $t$ attends to the shaded entries. The lower example selects $c_1$ and $c_3$ alongside the local window. The connectors mark the four-token stride. Each summary also includes the preceding block when available. Window sizes are schematic.}
  \label{fig:omegalm}
\end{figure}

\textbf{OmegaLM} is our general-purpose language model with sparse attention. In the 11-layer configuration shown in Figure~\ref{fig:omegalm}a, each layer combines causal self-attention with a mixture-of-experts (MoE) feed-forward network (FFN) at a residual width of 1,024. All layers use sliding-window attention (SWA) for local context. Four layers also use compressed sparse attention (CSA) to retrieve summaries of earlier token blocks (Figure~\ref{fig:omegalm}b).
 \textbf{OmegaLoop} reuses the middle eight layers as a shared recurrent core. Appendix~\ref{app:omegalm} describes the attention and MoE layers and lists the full configuration (Table~\ref{tab:omegalm}) in this study.

\FloatBarrier

\subsection{The OmegaLoop Backbone}
\label{sec:framework}
\label{sec:depth-design}

\begin{figure}[!t]
  \centering
  \includegraphics[width=\linewidth]{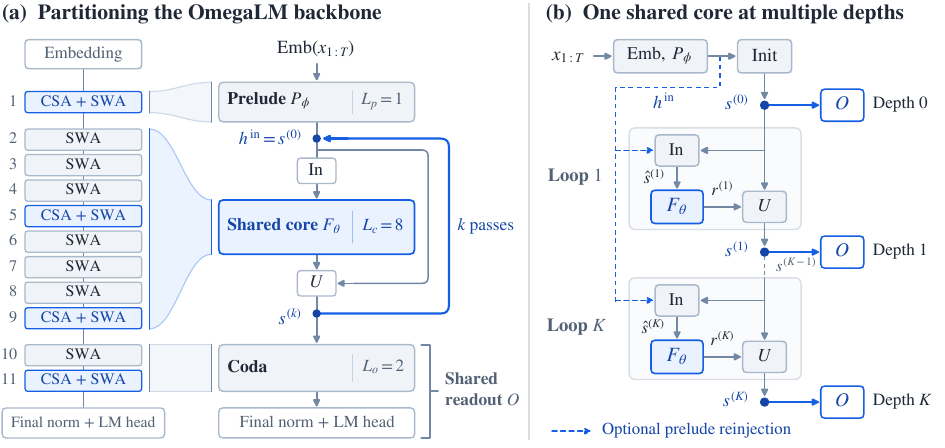}
  \caption{\textbf{From OmegaLM to OmegaLoop.} (a) Layer~1 forms the prelude $P_\phi$, layers 2--9 form the shared core $F_\theta$, and layers 10--11 form the coda. (b) Each pass updates the state and may also read $h^{\mathrm{in}}$ (dashed blue path). The shared readout $O$ maps $s^{(k)}$ to next-token logits at any depth, including $k=0$.}
  \label{fig:framework}
\end{figure}

Figure~\ref{fig:framework}a illustrates how we partition the layers of OmegaLM into a prelude, a shared core, and a coda to form the OmegaLoop backbone. Layer~1 serves as the prelude $P_\phi$ and processes the token embeddings of $x_{1:T}$ once to produce $h^{\mathrm{in}}$. The shared core $F_\theta$ comprises layers~2--9. Each pass traverses the same eight layers in order and reuses their attention and expert weights. After the selected number of core passes, layers~10 and~11 run once as the coda. A RMSNorm and a vocabulary projection tied to the embedding matrix convert the coda output to next-token logits.

Figure~\ref{fig:framework}b unrolls the computation to the maximum training depth $K$. The initialization operator $\mathit{Init}$ sets $s^{(0)}=h^{\mathrm{in}}$. At pass $k$, the input operator $\mathit{In}$ constructs $\hat s^{(k)}$ from the preceding state $s^{(k-1)}$ and, optionally, the prelude output (dashed blue path). The shared core maps $\hat s^{(k)}$ to $r^{(k)}$. The update operator $U$ then produces $s^{(k)}$, which can serve as input to the next pass or to the shared readout. The forward pass is
\begin{align}
  h^{\mathrm{in}} &= P_\phi(\mathit{Emb}(x_{1:T})), &
  s^{(0)} &= \mathit{Init}(h^{\mathrm{in}}), \notag\\
  \hat s^{(k)} &= \mathit{In}(s^{(k-1)},h^{\mathrm{in}}), &
  r^{(k)} &= F_\theta(\hat s^{(k)}), \label{eq:framework}\\
  s^{(k)} &= U(s^{(k-1)},r^{(k)};\hat s^{(k)}), &
  z^{(k)} &= O(s^{(k)}). \notag
\end{align}
For $1\leq k\leq K$, the basic decoder reads $s^{(k-1)}$ at the same token position. The core output $r^{(k)}$ includes the contributions of the residual connections around its attention and feed-forward layers. The three branches labeled $O$ in Figure~\ref{fig:framework}b share the same coda, final RMSNorm, and vocabulary projection. At depth zero, the coda reads the prelude output directly, giving $z^{(0)}=O(s^{(0)})$. For decoding, we select a target depth $k_\star\in\{1,\ldots,K\}$ and compute next-token logits as $z^{(k_\star)}=O(s^{(k_\star)})$.

\paragraph{Residual Width and Effective Depth.}
The \emph{residual width} $H$ is the number of dimensions in the residual stream at each token position. In OmegaLoop, $H=1{,}024$ at every layer and loop depth. The \emph{effective depth} $D(k)$ counts Transformer layer applications per prediction, including repeated visits to the same layer. Let $L_p$, $L_c$, and $L_o$ denote the numbers of layers in the prelude, core, and coda, respectively. With $k$ core passes, the effective depth is
\begin{equation}
  D(k)=L_p+kL_c+L_o=1+8k+2 .
  \label{eq:depth}
\end{equation}
Thus one, two, three, and four core passes yield 11, 19, 27, and 35 Transformer layer applications per prediction, respectively. With no core passes, $D(0)=3$. Table~\ref{tab:notation} summarizes the notation.

\begin{table}[!t]
  \centering
  \captionsetup{skip=4pt}\caption{\textbf{Notations.}}
  \label{tab:notation}
  \omTableStyle[1.01]
  \begin{tabular*}{\linewidth}{@{\hspace{8pt}}p{.23\linewidth}p{\dimexpr.77\linewidth-16pt-2\tabcolsep\relax}@{\hspace{8pt}}}
    \toprule
    \omCol{Symbol} & \omCol{Meaning} \\
    \midrule
    $t,\ k,\ K$ & Token position, loop depth, and maximum training depth \\
    $k_i,\ k_{\mathrm{fix}}$ & Assigned training depth of sequence $i$ and fixed training depth of the baseline \\
    $B,\ n_k$ & Global batch size and number of sequences assigned to depth $k$ \\
    $k_\star,\ d$ & Selected target decoding depth and shallow verification depth \\
    $H,\ D(k)$ & Residual width and number of Transformer layer applications at depth $k$ \\
    $L_p,\ L_c,\ L_o$ & Numbers of distinct layers in the prelude, core, and coda \\
    $s^{(k-1)},\ \hat s^{(k)},\ r^{(k)}$ & Incoming loop state, core input, and complete core output \\
    $s^{(k)},\ z^{(k)},\ \ell_{i,k}$ & Updated state, shared-readout logits, and loss for sequence $i$ at depth $k$ \\
    $N(v),\ \bar v$ & RMS normalization with learned per-dimension gains and unit gains, respectively \\
    \bottomrule
  \end{tabular*}
\end{table}

\begin{figure}[!t]
  \centering
  \includegraphics[width=\linewidth]{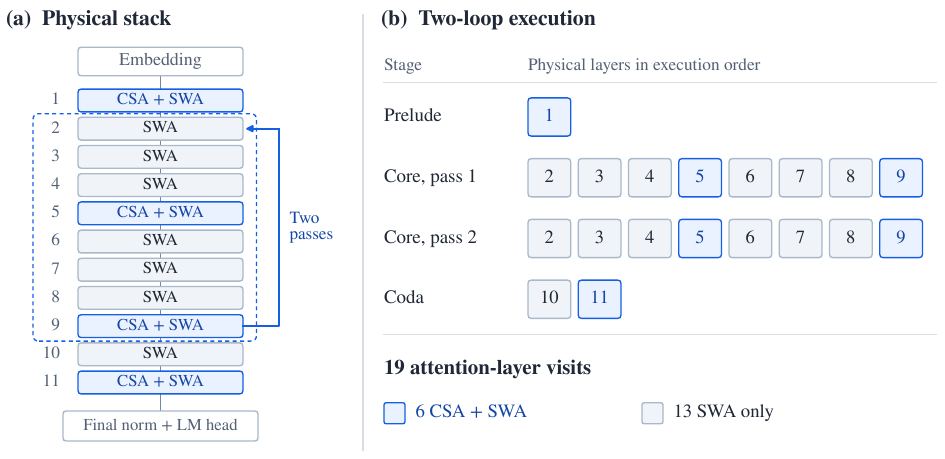}
  \caption{\textbf{Attention layout of the OmegaLoop backbone.} (a) Blue boxes mark layers that attend to both local tokens and retrieved compressed entries (CSA + SWA). The dashed outline encloses the eight layers of the shared core. (b) Numbers identify physical layers in execution order. With two loops, both passes visit layers 2--9 using the same weights, between a single prelude and a single coda.}
  \label{fig:backbone-attention}
\end{figure}

\paragraph{Attention Within the Shared Core.}
OmegaLoop retains the sparse attention layout of OmegaLM (Figures~\ref{fig:omegalm}a and~\ref{fig:backbone-attention}a). Layers 1, 5, 9, and 11 attend jointly to compressed entries and the most recent 128 tokens. The seven SWA-only layers use a 124-token window and 4 attention sinks.
Figure~\ref{fig:backbone-attention}b shows the core unrolled for two passes. Each pass starts at layer 2 and ends at layer 9, so it reaches the compressed history twice, at layers 5 and 9. The prelude and coda each contribute one further hybrid attention call, at layers 1 and 11, respectively. Altogether, six of the 19 layer visits use both local and compressed entries, and the other 13 use SWA alone. Each core pass maintains its own key--value (KV) cache. We do not reuse KV caches across loops in any of our experiments, and defer a discussion of KV cache reuse to Appendix~\ref{sec:kvreuse}.

\subsection{Cross-Loop Residual Updates}
\label{sec:clr}

\begin{figure}[!t]
  \centering
  \includegraphics[width=.98\linewidth]{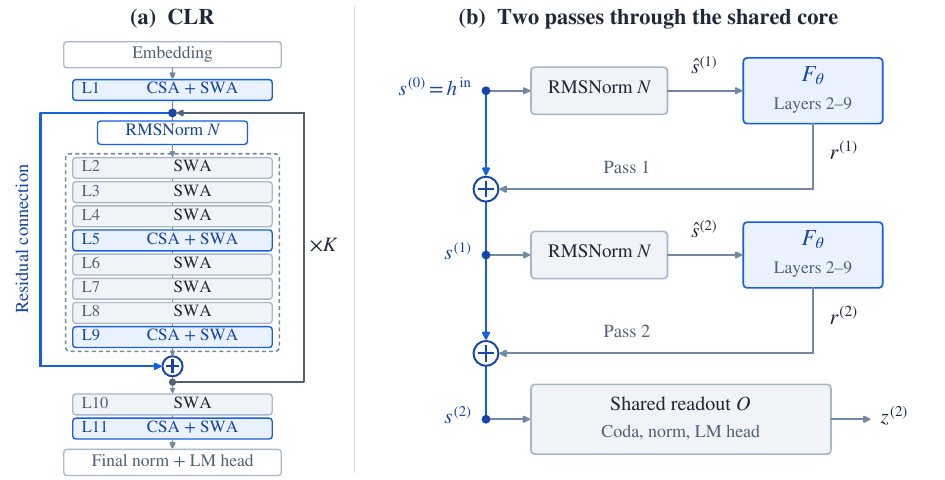}
  \captionsetup{hypcap=false}
  \captionof{figure}{\textbf{Cross-Loop Residual (CLR) updates.} (a) CLR wraps the shared core (layers 2--9, dashed box) in a pre-norm residual connection. The core reads an RMS-normalized copy of the state. The blue residual connection bypasses both RMSNorm $N$ and the core, adding the unnormalized state to the core output with unit weight. The gray loop-back arrow repeats this update for up to $K$ passes before the coda. Blue layer boxes combine CSA with SWA. (b) Two passes unrolled. Each pass adds its core output $r^{(k)}$ to the blue residual path, giving $s^{(1)}=h^{\mathrm{in}}+r^{(1)}$ and $s^{(2)}=h^{\mathrm{in}}+r^{(1)}+r^{(2)}$. The shared readout $O$ maps $s^{(2)}$ to logits $z^{(2)}$.}
  \label{fig:dependencies}
\end{figure}

This section introduces Cross-Loop Residual (CLR) updates, which define how the hidden state is carried forward and refined from one loop to the next. Section~\ref{sec:framework} leaves the input operator $\mathit{In}$ and the update operator $U$ unspecified. Their choice determines how the state evolves across passes, and it must serve two purposes. For prediction quality, the state should be refined stably from loop to loop, without collapsing or diverging as passes accumulate. For decoding, the update should apply the same lightweight operation at every loop, regardless of how many loops follow. Consequently, the state after any loop can be read out by the shared coda or passed to subsequent loops, while the remaining cross-loop computation stays minimal once the core outputs of multiple loops are available. CLR updates meet these requirements with the simplest choice that carries the state forward.

\paragraph{Update Rule.}
CLR applies the pre-norm residual pattern of each Transformer sublayer, $x+f(N(x))$, one level higher, to the entire shared core. As shown in Figure~\ref{fig:dependencies}a, the residual connection bypasses both RMSNorm and the entire shared core. Starting from the prelude output $s^{(0)}=h^{\mathrm{in}}$, each pass $k=1,\ldots,K$ computes
\begin{equation}
  \hat{s}^{(k)} = N\bigl(s^{(k-1)}\bigr), \qquad
  r^{(k)} = F_\theta\bigl(\hat{s}^{(k)}\bigr), \qquad
  s^{(k)} = s^{(k-1)} + r^{(k)}.
  \label{eq:clr}
\end{equation}
In terms of Eq.~\eqref{eq:framework}, $\mathit{Init}$ is the identity, $\mathit{In}$ normalizes the incoming state without reading $h^{\mathrm{in}}$ again, and $U$ adds the core output with unit weight. $N$ is a bias-free RMSNorm with one learned gain per dimension. The gains are shared across passes. Only the core input is normalized. The residual connection carries the unnormalized state unchanged. Because the core retains its own internal residual connections, $r^{(k)}$ is the full output of layer~9, and the outer sum nests a cross-loop residual around the per-sublayer residuals. CLR adds no gates, step sizes, or parameters that depend on the loop index or the total number of loops.

\paragraph{Unrolled Form.}
Figure~\ref{fig:dependencies}b unrolls two passes. The first pass forms $s^{(1)}=h^{\mathrm{in}}+r^{(1)}$. On the second pass, the core reads $N(s^{(1)})$ and the residual connection adds $s^{(1)}$ back, giving $s^{(2)}=h^{\mathrm{in}}+r^{(1)}+r^{(2)}$. In general,
\begin{equation}
  s^{(k)} = h^{\mathrm{in}} + \sum_{j=1}^{k} r^{(j)},
  \label{eq:clr-unrolled}
\end{equation}
so the prelude output enters every state directly, although the prelude runs only once, and each pass contributes an additive refinement on top of the preceding ones. During training, the Jacobian $\partial s^{(k)}/\partial s^{(k-1)} = I + \partial r^{(k)}/\partial s^{(k-1)}$ contains an identity term, so gradients from a readout at depth $k$ reach the prelude and every earlier pass without passing through a gate.

\paragraph{Implications for Decoding.}
Two properties of Eq.~\eqref{eq:clr} are used in later sections. First, because every pass applies the same operation, $s^{(k)}$ does not depend on the target depth. The shared readout $O$ can map it to logits $z^{(k)}=O(s^{(k)})$, and further passes can resume from the same $s^{(k)}$ without recomputation. ASD relies on this when it checks drafts at a shallow depth and continues to the target depth (Section~\ref{sec:speculative}). Second, by Eq.~\eqref{eq:clr-unrolled}, once the core outputs of several loops are available, the states at all depths follow by cumulative addition. SRP relies on this so that only elementwise additions remain sequential across loops (Section~\ref{sec:parallel}).

Section~\ref{sec:ext-state} compares CLR with two alternatives at 100B training tokens, one that reinjects the normalized prelude output into the core input at every pass and one that takes a gated step toward the core output. CLR attains the lowest validation NLL at two to four loops, and Appendix~\ref{sec:module-details} reports further comparisons with post-normalized and learned-step updates.


\subsection{Stochastic Loop Training}
\label{sec:exit-training}

For each state to also produce a useful prediction, $O$ must be trained on states from every supported depth. Otherwise, $O$ never sees these states.
Therefore, how we distribute supervision across depths determines the model's performance at every depth. If we supervise only a fixed final depth, intermediate states receive no direct prediction loss.
If we sample one depth per batch, each update supervises only one depth and leaves the others for later updates. If we compute predictions at every depth for every sequence, all sequences must run to depth $K$. This doubles the core computation of loop training. Instead, Stochastic Loop Training assigns one depth to each sequence.
In every batch, it keeps a fixed number of sequences at each depth. As a result, every update supervises all supported depths at the same cost as a fixed-depth baseline.

\begin{figure}[!t]
  \centering
  \includegraphics[width=\linewidth]{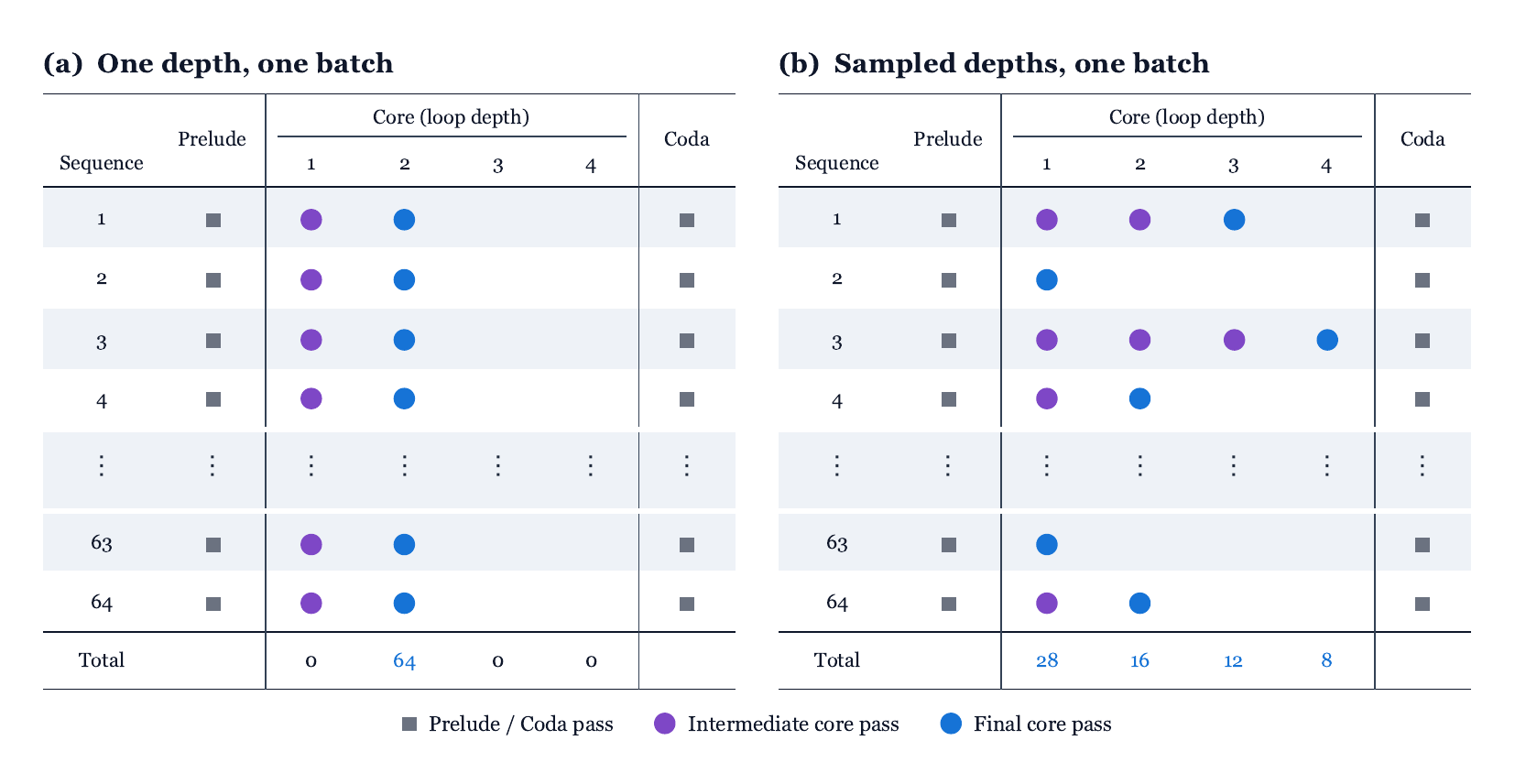}
  \caption{\textbf{Allocating 128 core passes across 64 sequences.} In row $i$, gray squares mark the prelude and coda, purple circles mark intermediate core passes, and the blue circle marks the final pass at depth $k_i$. The \emph{Total} row gives the number $n_k$ of sequences that finish at depth $k$. (a) All 64 sequences finish at depth two. (b) The four depths receive 28, 16, 12, and 8 sequences, respectively.}
  \label{fig:exit-training}
\end{figure}

\paragraph{Training Objective.}
In a batch of $B$ sequences, we assign each sequence $i$ a training depth $k_i\in\{1,\ldots,K\}$. We run the prelude once, run the shared core $k_i$ times with CLR, and apply $O$ once to the final state to produce $z^{(k_i)}$. The loss $\ell_{i,k_i}$ is the average next-token cross-entropy computed from $z^{(k_i)}$ for sequence $i$. Gradients from this single loss flow back through all $k_i$ core passes to the prelude. The fixed-depth baseline assigns the same depth $k_i=k_{\mathrm{fix}}$ to every sequence (Figure~\ref{fig:exit-training}a). Stochastic Loop Training uses different depths $k_i$ across sequences (Figure~\ref{fig:exit-training}b). The two training losses are
\begin{equation}
  \mathcal{L}_{\mathrm{fixed}} = \frac{1}{B}\sum_{i=1}^{B}\ell_{i,k_{\mathrm{fix}}},
  \qquad
  \mathcal{L}_{\mathrm{sampled}} = \frac{1}{B}\sum_{i=1}^{B}\ell_{i,k_i}.
  \label{eq:sampled}
\end{equation}

\paragraph{FLOPs-Aligned Stratified Depth Allocation.}
If we sample each $k_i$ independently, the computation changes from batch to batch. Some depths may also receive no sequences at all. Instead, we fix the number of sequences $n_k$ at each depth $k$. At every step, we randomly shuffle these depth assignments across the batch. Each count $n_k$ is a positive integer. Together, these counts sum to the batch size $B$ and match the average depth of the fixed-depth baseline:
\begin{equation}
  \sum_{k=1}^{K} n_k = B,
  \qquad
  \frac{1}{B}\sum_{k=1}^{K} k\,n_k = k_{\mathrm{fix}}.
  \label{eq:batch-depth}
\end{equation}
For $B=64$, $K=4$, and $k_{\mathrm{fix}}=2$, we set $(n_1,n_2,n_3,n_4)=(28,16,12,8)$ (Figure~\ref{fig:exit-training}b). This allocation takes $128$ core passes, the same as the $64\times2$ passes of the fixed-depth baseline (Figure~\ref{fig:exit-training}a). Both methods also run the prelude and coda once per sequence. Therefore, for equal-length sequences, they use the same training FLOPs per token. Section~\ref{sec:additional-main} compares these two training losses at the same compute cost.


\section{Speculative Decoding with Multi-Token Prediction}
\label{sec:speculative}

To speed up inference at target depth $k_\star$ without changing the model's outputs, we introduce \textbf{Aggressive Speculative Decoding (ASD)}. ASD pairs a fast, single-loop multi-token prediction (MTP) drafter with a two-stage verification process on the OmegaLoop backbone. In each round, the drafter proposes a block of tokens in parallel. The backbone first checks this block at a shallow depth. If enough tokens match these shallow predictions, the drafter immediately proposes another block. Once drafting stops, the backbone resumes from the saved shallow states. It then runs the remaining loops once to verify all drafted blocks together.
ASD builds on recent speculative decoding methods for looped Transformers, such as LoopSpec~\citep{cho2026loopspec} and LoopMax~\citep{lu2026loopmax}. For OmegaLoop, we introduce three key designs:
\begin{itemize}
  \item \textbf{Next-token draft alignment.} The drafter predicts the next token at every input position, including the starting anchor token. This matches the backbone's causal prediction format.
  \item \textbf{Uniform first-pass KV context.} The drafter reads only the backbone's first-pass KV cache as context. This keeps the cache depth consistent across both committed tokens and draft blocks.
  \item \textbf{Joint pretraining with stop-gradient.} We train the drafter together with the backbone during Stochastic Loop Training. To prevent interference, we block MTP gradients from updating the backbone parameters.
\end{itemize}

\subsection{Multi-Token Prediction in Looped Transformers}
\label{sec:mtp-background}

Speculative decoding speeds up generation by pairing a fast \emph{drafter} with a \emph{target} model that verifies multiple tokens in parallel~\citep{leviathan2023speculative}.
Given a prefix $x_{<t}$ and an \emph{anchor} token $x_t$, an MTP drafter predicts a \emph{draft block} of $M$ future tokens $(\hat{x}_{t+1}, \ldots, \hat{x}_{t+M})$ in one forward pass~\citep{gloeckle2024mtp}.
The target model then runs one causal pass over all $M+1$ tokens $[x_t, \hat{x}_{t+1}, \ldots, \hat{x}_{t+M}]$ to score the $M$ draft tokens at once.
Exact verification makes speculative decoding \emph{provably lossless} at any target depth $k_\star$.
In greedy decoding, the target accepts the longest matching prefix of draft tokens and adds its own prediction at the first mismatch.
If all $M$ draft tokens match, it adds one bonus token.
In stochastic decoding, rejection sampling uses the target and drafter probabilities to accept or resample each draft token.
This preserves the target model's exact output distribution~\citep{leviathan2023speculative}.

In a looped Transformer, verifying each draft block separately at depth $k_\star$ still takes $k_\star$ sequential core passes per block.
Recent methods use shallow loops to lower this cost.
LoopSpec~\citep{cho2026loopspec} drafts one token at a time from intermediate loop states while deeper loops verify earlier tokens.
LoopMax~\citep{lu2026loopmax} uses a single-loop drafter to propose blocks of tokens.
It then runs shallow checks on the target model to chain several blocks together before verifying them all in one full-depth pass.
However, two design choices in LoopMax conflict with OmegaLoop.
First, LoopMax applies bidirectional attention across the anchor and mask tokens, and predicts new tokens only at the mask positions.
Letting the anchor attend to the mask tokens breaks causal processing on a frozen backbone.
It also leaves the anchor position unused for prediction.
Second, LoopMax reads final-loop KV caches for committed tokens.
During chained drafting, this mixes final-loop caches from the committed prefix with shallow-loop caches from the draft blocks.
Mixing KV caches from different loop depths creates a distribution mismatch.
It also ties the drafter to a single target depth $k_\star$.
ASD solves both issues with \textbf{next-token draft alignment} and a uniform first-pass KV context.
As a result, a single drafter can work with any target depth $k_\star$.

\subsection{Inference with Aggressive Speculative Decoding}
\label{sec:asd-inference}

\begin{figure}[!htbp]
  \centering
  \includegraphics[width=0.9\linewidth]{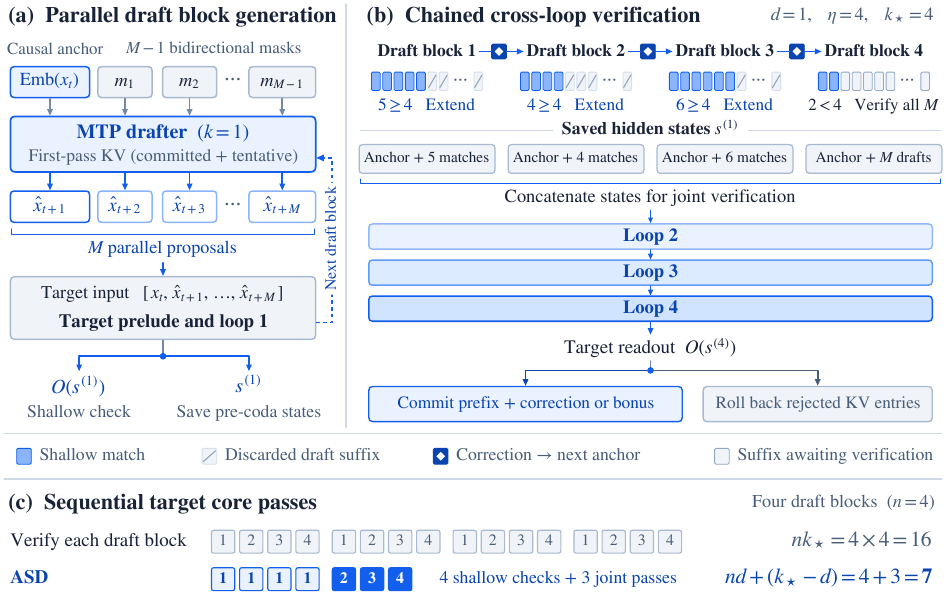}
  \caption{\textbf{Aggressive Speculative Decoding (ASD).}
    (a) A single-loop drafter reads the target's first-pass KV cache and proposes $M$ tokens in parallel with next-token alignment.
    (b) Shallow checks at depth $d=1$ gate multi-block extension; diamonds mark shallow corrections used as provisional anchors, and gray boxes mark pre-coda states $s^{(1)}$ saved for joint deep verification. All $M$ proposals of the stopping block are retained for the final check at depth $k_\star$.
    (c) Sequential calls to the target core for four draft blocks, labeled by loop index.}
  \label{fig:asd-verification}
\end{figure}

Figure~\ref{fig:asd-verification} shows one decoding round of ASD.
Each round separates two decisions.
A shallow check at depth $d$ ($1 \le d < k_\star$) decides whether to keep drafting.
Only the target model at depth $k_\star$ decides which tokens to accept.

\paragraph{Parallel Draft Block Generation.}
The drafter runs one pass through the OmegaLoop stack: the prelude, one CLR core pass, and the coda.
This uses $D(1) = L_p + L_c + L_o$ layers in total.
The drafter shares the frozen backbone weights.
It adds only its own attention projections and $M-1$ learned mask embeddings $m_1, \ldots, m_{M-1} \in \mathbb{R}^H$ (Section~\ref{sec:asd-training}).
Given a prefix $x_{<t}$ and an anchor token $x_t$, the drafter builds an $M$-token input block:
\begin{equation}
  u_t = \bigl[\mathit{Emb}(x_t),\, m_1,\, \ldots,\, m_{M-1}\bigr] \in \mathbb{R}^{M \times H}.
  \label{eq:draft-block}
\end{equation}
For \emph{next-token draft alignment}, we use an asymmetric attention mask inside $u_t$.
The anchor attends only to the prefix $x_{<t}$ and itself.
Each mask token attends to $x_{<t}$, the anchor, and all mask positions.
Every position predicts the next token.
The anchor position predicts $\hat{x}_{t+1}$, and mask $m_{j-1}$ predicts $\hat{x}_{t+j}$ for $j = 2, \ldots, M$.
This setup matches the backbone's causal prediction format and produces $M$ draft tokens from $M$ inputs.
Each target core pass keeps its own KV cache (Section~\ref{sec:depth-design}), but the drafter reads only the first-pass cache before position $t$.
Every shallow check ($1 \le d < k_\star$) runs the first core pass on the draft tokens and computes their first-pass KV cache (dashed arrow in Figure~\ref{fig:asd-verification}a).
As a result, the drafter always uses a \emph{uniform first-pass KV context} across both committed tokens and draft blocks at any target depth $k_\star$.

\paragraph{Shallow Check and Chained Drafting.}
Each round drafts up to $n_{\max}$ blocks before full-depth verification.
For block $b \in \{1, \ldots, n_{\max}\}$ starting at anchor position $t$, the target model runs the prelude and $d$ core passes ($1 \le d < k_\star$) causally over $[x_t, \hat{x}_{t+1}, \ldots, \hat{x}_{t+M}]$.
It computes the pre-coda states $s^{(d)}$ and the shallow readout $z^{(d)} = O(s^{(d)})$ (Figure~\ref{fig:asd-verification}a).
At depth $d$, we check the draft tokens starting from $\hat{x}_{t+1}$ using greedy matching or a shallow rejection test.
Let $c \in \{0, \ldots, M\}$ be the number of consecutive draft tokens accepted.
If $c \ge \eta$ and $b < n_{\max}$, we continue drafting.
We save $s^{(d)}$ for the anchor and the $c$ accepted tokens, and drop the remaining $M - c$ draft tokens.
The shallow prediction from $z_{t+c}^{(d)}$ then becomes the provisional anchor at position $t + c + 1$ for block $b + 1$.
This token is either the first correction or a bonus token when all $M$ tokens match.
Otherwise ($c < \eta$ or $b = n_{\max}$), drafting stops.
In this case, we save $s^{(d)}$ for the anchor and \emph{all} $M$ draft tokens in the final block.
We do this because depth $k_\star$ may still accept tokens rejected at depth $d$.
Specifically, OmegaLoop sets $d = 1$, $\eta = 4$, and $n_{\max} = 4$ (as shown in figure~\ref{fig:asd-verification}b).

\paragraph{Joint Deep Verification.}
Once drafting stops after $n \in \{1, \ldots, n_{\max}\}$ blocks, we concatenate all saved states $s^{(d)}$ in sequence order.
Because rejected tails were truncated after each intermediate block, these concatenated states match a single causal pass of depth $d$ over the full tentative chain.
Moreover, pass $d + 1$ takes only $s^{(d)}$ as its loop state input (Equation~\ref{eq:clr}), while passes $d + 1$ through $k_\star$ maintain independent per-loop KV caches over the committed prefix.
Therefore, the target model runs core passes $d + 1$ through $k_\star$ causally across the concatenated states in one joint pass.
It does not need to recompute the prelude or passes~$1$ through~$d$.
Next, we compute the final readout $z^{(k_\star)} = O(s^{(k_\star)})$ to verify the entire draft chain, including all provisional anchors.
This check uses exact greedy matching or rejection sampling.
We commit the accepted prefix along with the target model's correction or bonus token.
This new token becomes the anchor for the next round.
Finally, we remove all rejected positions from the KV cache of every pass.

\paragraph{Sequential Target Core Passes.}
Verifying $n$ draft blocks separately at depth $k_\star$ takes $n k_\star$ sequential passes through the target core.
During drafting, ASD runs $d$ shallow passes per block.
At the end, it runs the remaining $k_\star - d$ passes together across all blocks.
Excluding the single-loop drafter, this reduces the total number of sequential passes to
\begin{equation}
  n d + (k_\star - d).
  \label{eq:verify-passes}
\end{equation}
For example, with $k_\star = 4$, $d = 1$, and $n = 4$ blocks, ASD reduces this count from $16$ to $7$ (Figure~\ref{fig:asd-verification}c).

\subsection{Drafter Training}
\label{sec:asd-training}

We attach and train the drafter during the final stage of pretraining under Stochastic Loop Training (Section~\ref{sec:exit-training}).
By pairing shallow and deep assignments on each data-parallel rank, one sequence in every two-sequence micro-batch pair finishes at depth $k_i \in \{2, \ldots, K\}$.
We train the drafter on these multi-loop sequences to match the backbone's native exit predictions at depth $k_i$, while selecting the inference target depth $k_\star$ independently at test time.
Reusing the exit logits $z^{(k_i)}$ and inline first-pass KV caches---running only the coda once on $s^{(1)}$ without gradients---avoids additional backbone core passes.

Rather than expanding draft blocks at every token position, we randomly sample a fixed subset of anchor positions $t$ per selected sequence $i$ and evaluate their length-$M$ draft blocks in parallel.
Combined with late-stage attachment, this keeps total training compute at $1.01\times$ that of the backbone alone.
Let $q_{i,t,j}$ denote the drafter's distribution for token $x_{i,t+j}$, and let $p_{i,t,j}^{(k_i)} = \operatorname{softmax}(z_{i,t+j-1}^{(k_i)})$ denote the teacher distribution.
Following LoopMax~\citep{lu2026loopmax}, we combine next-token cross-entropy and $\ell_1$ distribution matching for each draft block:
\begin{equation}
  \mathcal{L}_{\mathrm{MTP}}(i,t)
    = \frac{1}{\sum_{j=1}^{M} w_j}
      \sum_{j=1}^{M} w_j \Bigl[
        -\lambda \log q_{i,t,j}(x_{i,t+j})
        + (1-\lambda)\,\bigl\|p_{i,t,j}^{(k_i)} - q_{i,t,j}\bigr\|_1
      \Bigr],
  \label{eq:mtp-loss}
\end{equation}
where $\lambda = 0.1$ and $w_j = \exp\bigl(-(j-1)/7\bigr)$.
Earlier positions receive larger weights because the first rejection invalidates the remaining suffix.

The drafter shares the token embedding, block RMSNorm layers, LatentMoE layers, CSA prefix compressors and indexers, and tied vocabulary projection with the backbone.
We detach all teacher distributions and prefix KV caches and freeze the shared weights in the drafter branch.
With an independent optimizer, $\mathcal{L}_{\mathrm{MTP}}$ updates only the drafter's attention projections and learned mask embeddings, adding 33.5M trainable parameters (0.70\% of the backbone).
The backbone receives no gradients from $\mathcal{L}_{\mathrm{MTP}}$ and is updated solely by its pretraining objective.
\section{Parallel Decoding Across Loops}
\label{sec:parallel}

We introduce {Shift-Residual Parallel (SRP) decoding}, which batches all $k_\star$ core evaluations for each token into a single call while preserving the residual connection across loops. Although additional loops improve OmegaLoop's prediction quality, standard CLR decoding requires each core pass to wait for the preceding pass at the same token position, causing per-token latency to grow roughly linearly with $k_\star$. SRP removes this sequential dependency by shifting the recurrent input to the previous token position while retaining the residual connection at the current position. This design allows all core evaluations to proceed in parallel, leaving only lightweight residual additions to be performed in loop order.


\subsection{Shifting the Cross-Loop Dependency}


\begin{figure}[!bp]
  \centering
  \includegraphics[width=\linewidth]{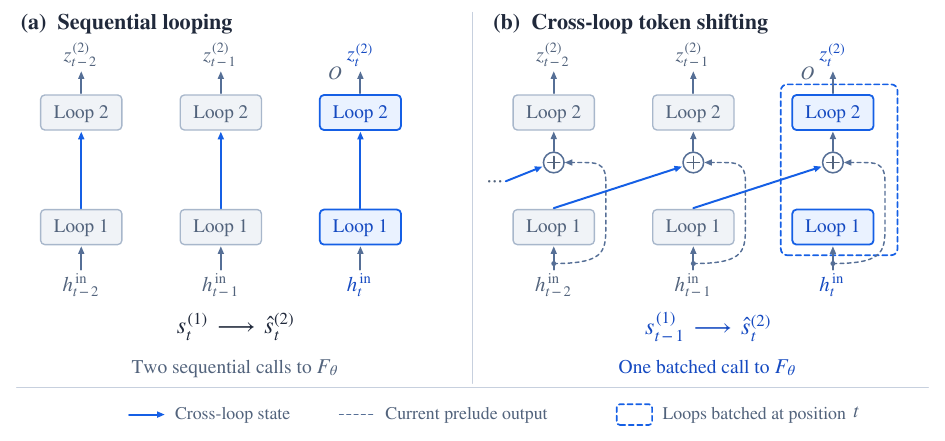}
  \caption{\textbf{Sequential looping versus cross-loop token shifting.} (a) The second loop depends on the first loop's output at the same position $t$, requiring two successive calls to the shared core. (b) With token shifting, the second loop reads the cached state from $t-1$, so both loops can run in a single batched call. 
  }
  \label{fig:plt-shift}
\end{figure}

In CLR (Eq.~\eqref{eq:clr}), loop~$k$ feeds $N(s_t^{(k-1)})$ to the shared core and carries $s_t^{(k-1)}$ through the residual connection. For $k>1$, forming the core input requires that the preceding loop be completed.
Consider the two loops in Figure~\ref{fig:plt-shift}a. The second loop must wait for the first to produce $s_t^{(1)}$. Following the Parallel Loop Transformer (PLT)~\citep{wu2025plt}, we shift this dependency back by one token (Figure~\ref{fig:plt-shift}b). The second loop combines the cached state $s_{t-1}^{(1)}$ with the current prelude output $h_t^{\mathrm{in}}$. Both core evaluations can now start as soon as the prelude finishes.

Shifting the residual connection as well would break the identity path that lets each loop refine the current token's representation. SRP therefore shifts only the dependency at the core input.

\begin{figure}[!bp]
  \centering
  \noindent\makebox[\linewidth][l]{\textbf{(a) Shift-Residual Parallel Update}}\par
  \vspace{4pt}
  \includegraphics[width=\linewidth]{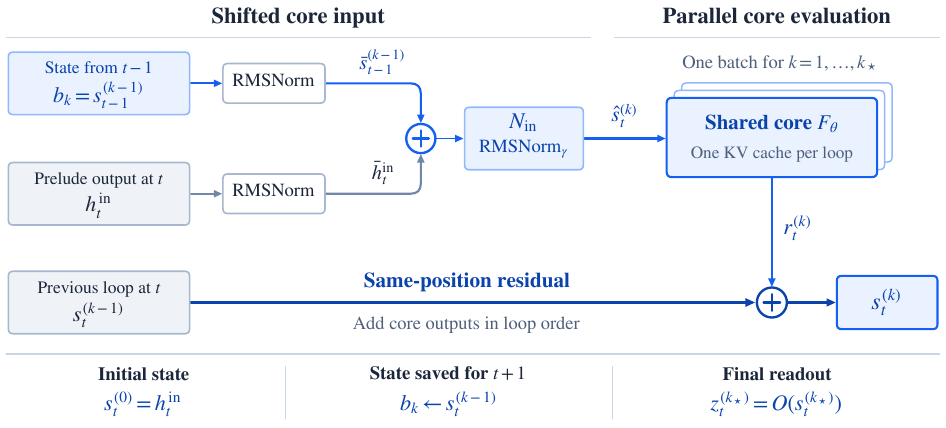}\par
  \vspace{8pt}
  \noindent\makebox[\linewidth][l]{\textbf{(b) Two Consecutive SRP Decoding Steps} \quad ($k_\star=3$)}\par
  \vspace{4pt}
  \includegraphics[width=\linewidth]{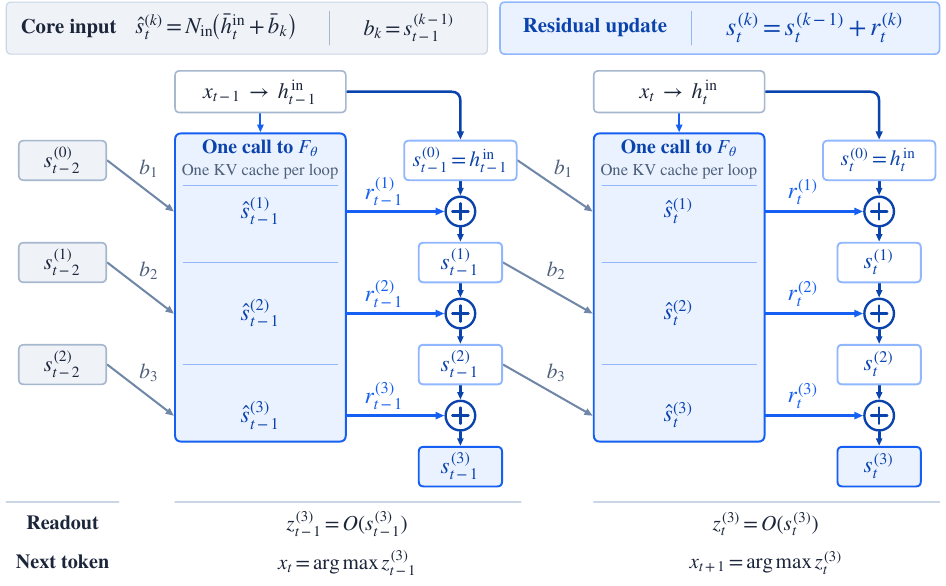}
  \caption{\textbf{Shift-Residual Parallel (SRP) decoding.}
  (a) The two input branches use parameter-free RMS normalization, while $N_{\mathrm{in}}$ applies RMSNorm with a learnable per-dimension scale shared across all loops. The same-position residual bypasses the core.
  (b) At each position, the shared core evaluates all three loops in parallel. In loop~2, the shifted state $b_2=s_{t-1}^{(1)}$ (diagonal arrow) helps form $\hat{s}_t^{(2)}$. The vertical path preserves $s_t^{(1)}$ for the update $s_t^{(2)}=s_t^{(1)}+r_t^{(2)}$. The token $x_t$ generated at $t-1$ becomes the input at $t$.}
  \label{fig:srp-schedule}
\end{figure}

\subsection{Shift-Residual Parallel Updates}
Figure~\ref{fig:srp-schedule}a shows two paths. The upper path combines the cached state $b_k=s_{t-1}^{(k-1)}$ with the current prelude output $h_t^{\mathrm{in}}$. The lower path carries $s_t^{(k-1)}$ unchanged to the residual addition.

To prevent either input from dominating the sum, we normalize $h_t^{\mathrm{in}}$ and $b_k$ separately before adding them.
We then apply a shared RMSNorm to the sum,
\begin{equation}
\hat{s}_t^{(k)} = N_{\mathrm{in}}\!\left(\bar{h}_t^{\mathrm{in}}+\bar{b}_k\right)
                = N_{\mathrm{in}}\!\left(\bar{h}_t^{\mathrm{in}}+\bar{s}_{t-1}^{(k-1)}\right).
\label{eq:shift}
\end{equation}
The overbar denotes parameter-free RMS normalization. $N_{\mathrm{in}}$ has a learnable scale for each dimension, shared across loops. Since $s_t^{(0)}=h_t^{\mathrm{in}}$, the first loop reads the previous prelude output $b_1=h_{t-1}^{\mathrm{in}}$. At the start of a sequence, we set all $b_k$ to zero.

Because every $b_k$ is already available when the prelude finishes, the shared core can compute $r_t^{(k)}=[F_\theta(\hat{s}_{1:t}^{(k)})]_t$ for all loops in parallel. Following CLR, we add each output to the preceding loop's state at the same position,
\begin{equation}
s_t^{(k)} = s_t^{(k-1)} + r_t^{(k)}.
\label{eq:fusion}
\end{equation}
Only these elementwise additions must proceed in loop order. In Figure~\ref{fig:srp-schedule}b, the horizontal arrows deliver the core outputs to the vertical residual path, where the decoder accumulates them starting from $s_t^{(0)}$.

\subsection{Batched Execution and Sequential Depth}
\label{sec:parallel-execution}

Figure~\ref{fig:srp-schedule}b traces two consecutive decoding steps with $k_\star=3$. The decoder selects $x_t$ from the logits at $t-1$ and passes it to the prelude at $t$. The diagonal arrows show how the decoder updates the hidden states used in Eq.~\eqref{eq:shift}. For example, loop~2 reads $b_2=s_{t-2}^{(1)}$ at position $t-1$ and $b_2=s_{t-1}^{(1)}$ at position $t$. Each loop also maintains its own KV cache for attention.

At position $t$, the decoder stacks the three core inputs along the batch dimension. One call to $F_\theta$ returns $r_t^{(1)},r_t^{(2)},r_t^{(3)}$. Since $b_2$ is already available, the core can compute $r_t^{(2)}$ alongside $r_t^{(1)}$. The second loop needs $s_t^{(1)}$ only at the second $\oplus$ on the vertical path. After the third addition, the shared readout produces $z_t^{(3)}=O(s_t^{(3)})$ to predict $x_{t+1}$. The core evaluations thus run in parallel within each step, while token generation remains autoregressive.


Algorithm~\ref{alg:srp} generalizes this schedule to any supported target depth $k_\star$. During prefill (lines~1--3), the decoder processes all prompt positions in parallel within each loop and runs the loops in order to initialize the caches. During decoding (lines~4--7), the decoder batches all $k_\star$ core evaluations, accumulates the outputs according to Eq.~\eqref{eq:fusion}, and saves $b_k\gets s_t^{(k-1)}$ for the next step. The prelude, core, and coda use their respective prefix KV caches.

\newcounter{srpalgorithm}
\begin{center}
\begin{minipage}{\linewidth}
\small
\refstepcounter{srpalgorithm}\label{alg:srp}%
\hrule\smallskip
\textbf{Algorithm \thesrpalgorithm}\quad Greedy generation with Shift-Residual Parallel (SRP) decoding
\smallskip\hrule\smallskip
\renewcommand{\arraystretch}{1.15}\begin{tabular}{@{}r@{\hspace{0.7em}}p{\dimexpr\linewidth-2em\relax}@{}}
 & \textbf{Prefill} the prompt $x_{1:T}$ with empty caches.\\
1 & Compute the prelude states $s_{1:T}^{(0)}=h_{1:T}^{\mathrm{in}}$.\\
2 & For $k=1,\ldots,k_\star$ in order, form the inputs at all prompt positions using Eq.~\eqref{eq:shift}, run the causal core to populate loop $k$'s attention cache, and update $s_{1:T}^{(k)}$ using Eq.~\eqref{eq:fusion}.\\
3 & Save $b_k\gets s_T^{(k-1)}$ for all $k$. Emit the first token $x_{T+1}\gets\arg\max O(s_T^{(k_\star)})$.\\[3pt]
 & \textbf{Decode} for $t=T+1,T+2,\ldots$ until the stopping criterion is met.\\
4 & Compute $h_t^{\mathrm{in}}\gets P_\phi(\mathit{Emb}(x_t))$. Set $s_t^{(0)}\gets h_t^{\mathrm{in}}$ and form $\hat{s}_t^{(k)}\gets N_{\mathrm{in}}(\bar{h}_t^{\mathrm{in}}+\bar{b}_k)$ for all $k$.\\
5 & Run the shared core on all $k_\star$ inputs in one batch, updating each loop's KV cache and returning $r_t^{(1)},\ldots,r_t^{(k_\star)}$.\\
6 & For $k=1,\ldots,k_\star$ in order, set $s_t^{(k)}\gets s_t^{(k-1)}+r_t^{(k)}$.\\
7 & Save $b_k\gets s_t^{(k-1)}$ for all $k$. Emit $x_{t+1}\gets\arg\max O(s_t^{(k_\star)})$.
\end{tabular}
\smallskip\hrule
\end{minipage}
\end{center}


Sequential CLR and SRP have the same effective depth $D(k_\star)=L_p+k_\star L_c+L_o$. In sequential CLR, all $D(k_\star)$ layer calls lie on the critical path, giving 19 calls at two loops and 27 at three. 
At four loops, SRP reduces the number of sequential Transformer layer calls from 35 to 11, a $3.18\times$ reduction in sequential depth. The actual improvement in latency depends on the cost of processing the larger effective batch, including attention, expert computation, and KV cache accesses.
In SRP, each core layer processes all loops in one batch, so the number of sequential layer calls stays at $L_p+L_c+L_o=11$ per token. Each additional loop still increases attention and expert computation as well as KV traffic, so the latency benefit depends on batch size and context length.

\newif\ifomOutlineRefs
\omOutlineRefsfalse
\newcommand{\omOutline}[1]{\ifomOutlineRefs\textcolor[HTML]{E0182B}{\textbf{(#1)}}\fi}
\newcommand{\omOutlineStar}{\ifomOutlineRefs\textsuperscript{*}\,\fi}

\begingroup
\setlength{\intextsep}{7pt plus 1pt minus 1pt}
\captionsetup[table]{skip=5pt}
\newcommand{\omNR}{\textcolor{black!55}{\ensuremath{\circ}}}
\newcommand{\omNA}{\textcolor{omMuted}{\textemdash}}
\newcommand{\omHead}[1]{\omGroup{#1}}

\section{Experiments}
\label{sec:quality}


\subsection{Experimental Setup}
\label{sec:baselines}
\label{sec:additional-setup}

\paragraph{Models.}
All models use the 11-layer OmegaLM backbone introduced in Section~\ref{sec:omegalm}, a 4.8B-parameter MoE with a residual width of 1,024. Layers 1, 5, 9, and 11 combine CSA with SWA, and the other seven layers use SWA alone (Figure~\ref{fig:omegalm}a). The models differ only in how the core (layers 2--9) is repeated and supervised (Figure~\ref{fig:baselines}). We write $K$ for the maximum training depth and $k$ for the inference depth, and label each evaluation by $(K,k)$.
\begin{itemize}
  \item \textbf{NoLoop} visits each layer once ($K=1$, 11 layer applications).
  \item \textbf{VanillaLoop} feeds the output of layer~9 directly back to layer~2 for a second pass ($K=2$). Each layer keeps its internal residual connections, but no residual path spans the core.
  \item \textbf{CLR-loop$K$} adds the cross-loop residual of Eq.~\eqref{eq:clr} and supervises every sequence at the fixed depth $k_{\mathrm{fix}}=K$. \textbf{CLR-loop2} has the same 19 layer applications as Vanilla Loop, and \textbf{CLR-loop4} has 35 (Eq.~\eqref{eq:depth}).
  \item \textbf{OmegaLoop} uses the same CLR update with $K=4$ and trains with Stochastic Loop Training, assigning 28, 16, 12, and 8 of the 64 sequences in each batch to depths one through four (Section~\ref{sec:exit-training}).
\end{itemize}

\begin{figure}[!htb]
  \centering
  \includegraphics[width=\linewidth]{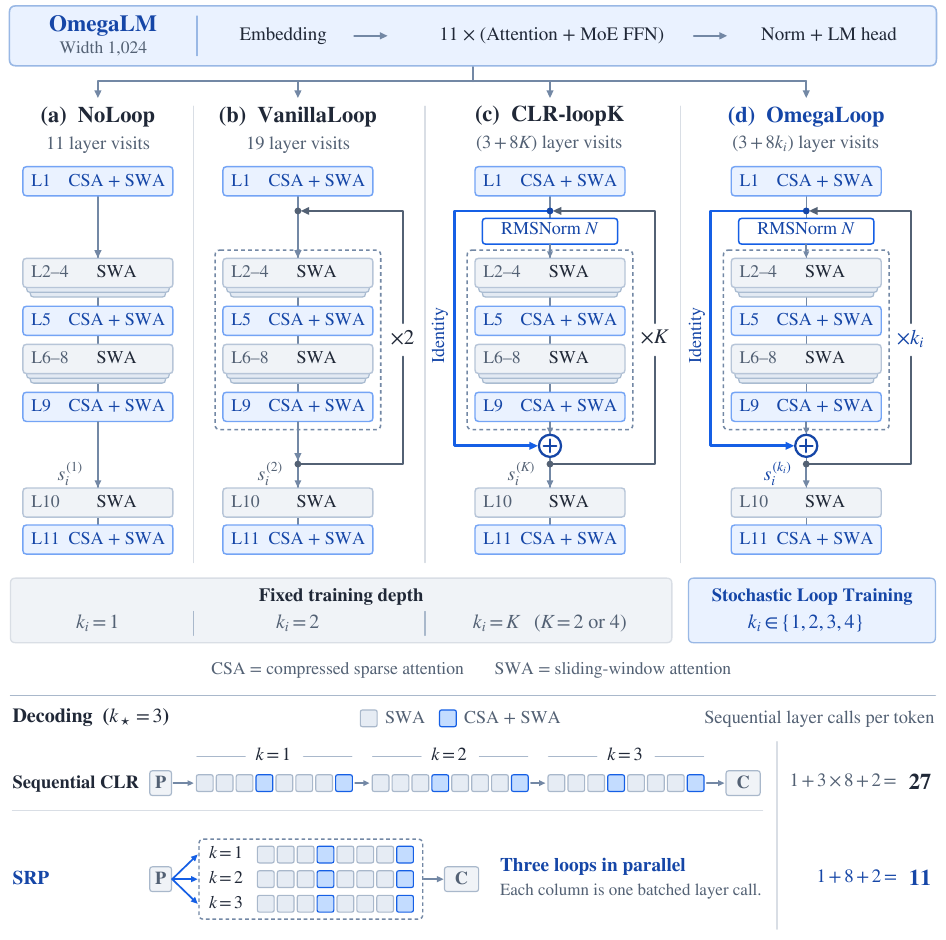}
  \caption{\textbf{Architectures of OmegaLoop and its main baselines.}
  Each gray stack represents three SWA layers. (a) NoLoop visits each layer once. (b) Vanilla Loop runs layers~2--9 (dashed box) twice. (c) CLR-loop$K$ adds the blue identity path and fixes $K$ at two or four per model. (d) OmegaLoop uses the same CLR update and assigns one depth $k_i$ to each sequence, covering all four depths in every batch. The lower panel illustrates the number of sequential layer calls per token for CLR and SRP at \(k_\star = 3\). P and C denote the prelude and coda, respectively.}
  \label{fig:baselines}
\end{figure}

\paragraph{Training.}
All models are pretrained from scratch on the same in-house text corpus for up to 100B tokens, using packed sequences of 32,768 tokens and a batch size of 64. We use AdamW with a peak learning rate of $2\times10^{-4}$, 400 warm-up steps, and a cosine decay over the final step (Appendix~\ref{sec:repro}).

\paragraph{Matched Training Compute.}
We fix the training compute to that of VanillaLoop on 100B tokens. CLR-loop2 and OmegaLoop both run 128 core passes per batch and therefore also process 100B tokens. CLR-loop4 runs 256 core passes per batch and processes 67.73B tokens within the same budget. NoLoop processes 100B tokens with $0.76\times$ the budget. 

\paragraph{Evaluation.}
At every depth $k \le K$, we report the mean next-token negative log-likelihood (NLL) on a held-out set of 1M validation tokens, evaluating all models on identical validation windows. For a fixed-depth model, evaluating at $k<K$ applies the shared readout $O$ to states that never received a direct prediction loss. 
Section ~\ref{sec:ext-downstream} extends the evaluation to five downstream tasks and the RULER long-context benchmark ~\citep{hsieh2024ruler}.
Sections~\ref{sec:ext-spec} and~\ref{sec:ext-srp} describe the decoding acceleration measurements.

\subsection{Prediction Quality Across Loop Depths}
\label{sec:additional-main}

We first compare fixed-depth and Stochastic Loop Training by validation NLL at every depth (Table~\ref{tab:ext-main}), then test whether the gains from additional loops carry over to downstream and long-context tasks.

\subsubsection{Fixed-Depth and Stochastic Loop Training}

\begin{table}[!t]
  \centering
  \caption{\textbf{Validation NLL by training regime and loop depth.} FLOPs are relative to Vanilla Loop. Parentheses show effective depth $D(k)$. In each row, the lowest NLL is bold and the second lowest is underlined. Dashes denote $k>K$.}
  \label{tab:ext-main}
  \omTableStyle
  \begin{tabular*}{\linewidth}{@{\extracolsep{\fill}\hspace{8pt}}llccccccc@{\hspace{8pt}}}
    \toprule
    \multicolumn{2}{c}{\omGroup{Model}} & \multicolumn{3}{c}{\omGroup{Training}} & \multicolumn{4}{c}{\omGroup{Validation NLL $\downarrow$ by loop depth}} \\
    \cmidrule(lr){1-2}\cmidrule(lr){3-5}\cmidrule(lr){6-9}
    \omCol{Family} & \omCol{Variant} & \omCol{$K$} & \omCol{Tokens (B)} & \omCol{FLOPs}
    & \omCol{$k=1$}~{\color{omMuted}(11)} & \omCol{$k=2$}~{\color{omMuted}(19)}
    & \omCol{$k=3$}~{\color{omMuted}(27)} & \omCol{$k=4$}~{\color{omMuted}(35)} \\
    \midrule
    \omHead{OmegaLM}  & NoLoop       & 1 & 100 & $0.76\times$ & \textbf{1.4038} & \omNA & \omNA & \omNA \\
                      & VanillaLoop  & 2 & 100 & $1.00\times$ & \underline{1.9446} & \textbf{1.3509} & \omNA & \omNA \\
                      & CLR-loop2    & 2 & 100 & $1.00\times$ & \underline{2.6672} & \textbf{1.3433} & \omNA & \omNA \\
                      & CLR-loop4    & 4 & 67.73 & $1.00\times$ & 7.4525 & 4.2586 & \underline{1.9407} & \textbf{1.3567} \\
    \addlinespace[2pt]
    \omBand
    \multicolumn{2}{@{\hspace{8pt}}l}{\omHead{OmegaLoop}} & 4 & 100 & $1.00\times$ & 1.4068 & 1.3627 & \underline{1.3527} & \textbf{1.3508} \\
    \bottomrule
  \end{tabular*}
\end{table}

\paragraph{Fixed-Depth Models Specialize to Their Training Depth.}
Each fixed-depth model is accurate only at the depth it was trained for. At $k=2$, CLR-loop2 achieves the lowest NLL among all models (1.3433), followed by Vanilla Loop (1.3509). One pass earlier, their NLL rises to 2.6672 and 1.9446, respectively. CLR-loop4 degrades even more at shallow depths, reaching 1.9407 at $k=3$ and 4.2586 at $k=2$. These states feed further computation during training, but the readout never learns to predict from them.

\paragraph{One Model Serves All Depths.}
OmegaLoop makes predictions at all depths, and its NLL decreases monotonically from 1.4068 at $k=1$ to 1.3627, 1.3527, and 1.3508 at $k=2,3,4$. At $k=1$, its NLL is 0.0029 higher than that of NoLoop (1.4038), a model trained only at this depth, and 1.2604 lower than that of CLR-loop2 (2.6672). Although the average training depth is two, the third and fourth loops still have lower NLLs. The second loop alone accounts for 0.0441, or 79\% of the total NLL reduction of 0.0559. Supporting all four depths at the training compute of a single fixed depth has a cost. At $k=2$, OmegaLoop is 0.0194 above CLR-loop2 (1.3433), and even at $k=4$ it remains 0.0076 above CLR-loop2 at its training depth.

\paragraph{Comparison Across Loop Depths.}
Figure~\ref{fig:loop-depth-gaps} shows that OmegaLoop makes progressively more accurate predictions as loops are added, both during training and at matched training compute. Figure~\ref{fig:loop-depth-gaps}a tracks the NLL range across depths (maximum minus minimum) over ten checkpoints. For CLR-loop2, the gap between $k=1$ and $k=2$ ranges from 1.2087 to 6.4836, whereas OmegaLoop's range across all four depths never exceeds 0.0752. At 100B tokens, the range for CLR-loop2 is $23.7\times$ that for OmegaLoop (1.3239 vs.\ 0.0559). A small range alone does not imply monotonic gains, so we also check the order across depths. The fourth loop slightly increases OmegaLoop's NLL at 10B and 20B tokens, but from 30B tokens onward, each additional loop lowers NLL at every checkpoint (Appendix~\ref{app:depth-trajectory}). As shown in Figure~\ref{fig:loop-depth-gaps}b, CLR-loop4 exhibits a substantial variation in prediction quality across loop depths, with validation NLL decreasing sharply from 7.4525 at \(k=1\) to 1.3567 at \(k=4\). The particularly high NLL at \(k=1\) indicates poor shallow-loop prediction quality, which helps explain the limited effectiveness of ASD on CLR-loop4, as ASD relies on accurate shallow predictions to guide further drafting.

\begin{figure}[!t]
  \centering
  \includegraphics[width=.90\linewidth]{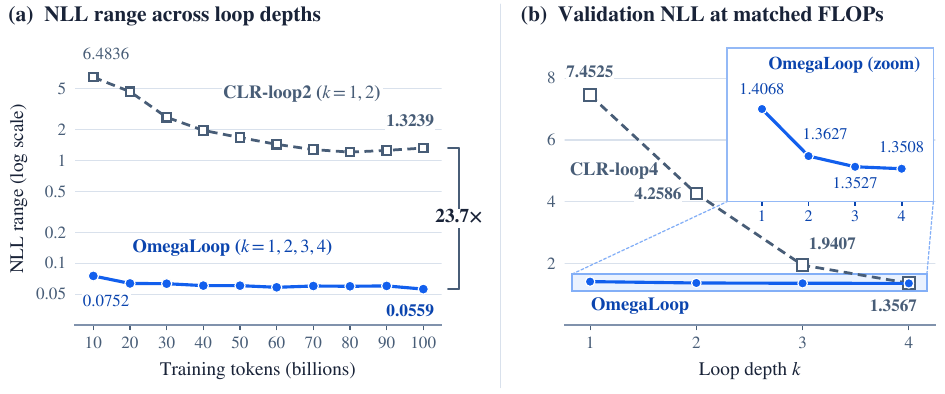}
  \caption{\textbf{Validation NLL across loop depths.}
  (a)~At each checkpoint, we compute the NLL range (maximum minus minimum) over $k\in\{1,2\}$ for CLR-loop2 and $k\in\{1,2,3,4\}$ for OmegaLoop. The vertical axis is logarithmic.
  (b)~At matched training FLOPs, we compare CLR-loop4 (67.73B tokens) with OmegaLoop (100B tokens) at all four depths. The inset shows OmegaLoop's NLL on a finer scale.}
  \label{fig:loop-depth-gaps}
\end{figure}

\subsubsection{Downstream and Long-Context Evaluation}
\label{sec:ext-downstream}

We evaluate the same OmegaLoop checkpoint at $k=2,3,4$ on five downstream tasks and on RULER~\citep{hsieh2024ruler}. For RULER, we vary the context length from 4K to 32K tokens. We evaluate each fixed-depth baseline at its training depth (Tables~\ref{tab:ext-general} and~\ref{tab:ext-long}).

\begin{table}[!t]
  \centering
  \caption{\textbf{General downstream evaluation.} We use 5-shot nucleus sampling (temperature 0.2, top-$p$ 0.95) on 2,320 items, including the 444 of 500 RepoBench items that fit in 32K tokens. Task scores are percentages (mean $\pm$ standard deviation over three seeds). \emph{General average} is the macro average over the five tasks, excluding NLL. The best score per row is bold and the second best is underlined.}
  \label{tab:ext-general}
  \omTableStyle[1.16]\fontsize{8.1}{10}\selectfont\setlength{\tabcolsep}{1.5pt}
  \newcommand{\downstreamDepth}[1]{\makebox[.087\linewidth][c]{\omCol{$k=#1$}}}
  \begin{tabular*}{\linewidth}{@{\extracolsep{\fill}\hspace{8pt}}lccccccc@{\hspace{8pt}}}
    \toprule
    & \multicolumn{4}{c}{\omGroup{OmegaLM}} & \multicolumn{3}{c}{\omGroup{OmegaLoop}} \\
    \cmidrule(lr){2-5}\cmidrule(lr){6-8}
    \omCol{Model} & \omCol{NoLoop} & \omCol{VanillaLoop} & \omCol{CLR-loop2} & \omCol{CLR-loop4} & \downstreamDepth{2} & \downstreamDepth{3} & \downstreamDepth{4} \\
    $(K,k)$ & $(1,1)$ & $(2,2)$ & $(2,2)$ & $(4,4)$ & $(4,2)$ & $(4,3)$ & $(4,4)$ \\
    NLL $\downarrow$ & 1.4038 & 1.3509 & \textbf{1.3433} & 1.3567 & 1.3627 & 1.3527 & \underline{1.3508} \\
    \midrule
    \multicolumn{8}{@{\hspace{8pt}}l}{\omHead{Mathematics}}\\
    CMATH & $20.13\omSD{0.42}$ & $\underline{26.13}\omSD{1.01}$ & $\mathbf{27.40}\omSD{0.40}$ & $22.93\omSD{0.50}$ & $23.20\omSD{0.69}$ & $22.87\omSD{0.58}$ & $23.80\omSD{0.20}$ \\
    \addlinespace[3pt]
    \multicolumn{8}{@{\hspace{8pt}}l}{\omHead{Code}}\\
    MBPP+ & $4.96\omSD{1.07}$ & $\mathbf{11.52}\omSD{0.93}$ & $9.57\omSD{0.27}$ & $\underline{11.26}\omSD{0.77}$ & $8.69\omSD{1.07}$ & $9.49\omSD{0.41}$ & $9.93\omSD{0.81}$ \\
    RepoBench & $13.29\omSD{0.39}$ & $15.62\omSD{0.47}$ & $14.79\omSD{0.13}$ & $15.09\omSD{0.60}$ & $\mathbf{16.67}\omSD{0.23}$ & $\underline{15.99}\omSD{0.23}$ & $15.62\omSD{0.34}$ \\
    \addlinespace[3pt]
    \multicolumn{8}{@{\hspace{8pt}}l}{\omHead{Reasoning and Reading}}\\
    HotpotQA (distractor) & $20.80\omSD{0.20}$ & $22.67\omSD{0.61}$ & $24.47\omSD{0.50}$ & $\mathbf{30.87}\omSD{0.76}$ & $24.13\omSD{0.42}$ & $26.53\omSD{1.36}$ & $\underline{27.00}\omSD{0.20}$ \\
    HotpotQA (fullwiki) & $18.00\omSD{0.40}$ & $18.00\omSD{0.00}$ & $21.33\omSD{0.81}$ & $\mathbf{24.87}\omSD{1.01}$ & $21.87\omSD{0.42}$ & $23.27\omSD{0.23}$ & $\underline{23.93}\omSD{0.76}$ \\
    \midrule
    \omBand
    \omCol{General average} & $15.44\omSD{0.08}$ & $18.79\omSD{0.29}$ & $19.51\omSD{0.21}$ & $\mathbf{21.00}\omSD{0.62}$ & $18.91\omSD{0.32}$ & $19.63\omSD{0.33}$ & $\underline{20.06}\omSD{0.07}$ \\
    \bottomrule
  \end{tabular*}
\end{table}

\paragraph{Average Performance.}
OmegaLoop's average score rises with depth, from 18.91 at $k=2$ to 19.63 at $k=3$ and 20.06 at $k=4$. At $k=4$, it exceeds NoLoop, Vanilla Loop, and CLR-loop2. Against the fixed-depth baselines at matching depths, OmegaLoop trails CLR-loop2 by 0.60 points at $k=2$ (18.91 vs.\ 19.51) and CLR-loop4 by 0.94 points at $k=4$ (20.06 vs.\ 21.00). The second gap arises even though OmegaLoop has the lower validation NLL at $k=4$. Its largest contribution comes from HotpotQA (distractor), where CLR-loop4 leads by 3.87 points.


\begin{table}[!t]
  \centering
  \caption{\textbf{RULER scores by context length.}
  Scores are RULER's official string-match accuracy (\%) on 1,300 items
  (13 tasks $\times$ 4 lengths $\times$ 25 items), averaged over the 13 tasks at each length.
  Decoding uses nucleus sampling (temperature 0.2, top-$p$ 0.95);
  entries are mean $\pm$ standard deviation over three seeds.
  $K$ is the maximum training depth and $k$ is the inference depth;
  OmegaLoop variants share one $K=4$ checkpoint.
  In each column, the best score is bold and the second best is underlined.}
  \label{tab:ext-long}
  \omTableStyle[1.16]\setlength{\tabcolsep}{0pt}
  \newcommand{\rulerLength}[1]{\makebox[.14\linewidth][c]{\omCol{#1}}}
  \begin{tabular}{@{\hspace{8pt}}llccccc@{}}
    \toprule
    \multicolumn{3}{c}{\omGroup{Model configuration}} &
    \multicolumn{4}{c}{\omGroup{RULER score ($\uparrow$) by context length}} \\
    \cmidrule(lr){1-3}\cmidrule(lr){4-7}
    \makebox[\dimexpr.17\linewidth-8pt\relax][l]{\omCol{Family}} &
    \makebox[.16\linewidth][l]{\omCol{Variant}} &
    \makebox[.11\linewidth][c]{\omCol{$(K,k)$}} &
    \rulerLength{4K} & \rulerLength{8K} &
    \rulerLength{16K} & \rulerLength{32K} \\
    \midrule
    \omHead{OmegaLM} & NoLoop      & $(1,1)$
      & $45.41\omSD{1.30}$ & $45.38\omSD{1.25}$
      & $38.92\omSD{0.96}$ & $30.41\omSD{0.19}$ \\
                    & VanillaLoop & $(2,2)$
      & $48.48\omSD{0.32}$ & $44.76\omSD{0.82}$
      & $39.77\omSD{1.17}$ & $35.08\omSD{0.81}$ \\
                    & CLR-loop2   & $(2,2)$
      & $55.36\omSD{1.30}$ & $52.67\omSD{0.70}$
      & $46.96\omSD{1.00}$ & $\mathbf{44.63}\omSD{0.25}$ \\
                    & CLR-loop4   & $(4,4)$
      & $55.79\omSD{0.64}$ & $51.43\omSD{1.21}$
      & $44.12\omSD{0.27}$ & $39.57\omSD{1.42}$ \\
    \addlinespace[2pt]
    \omBand
    \omHead{OmegaLoop} & $k=2$    & $(4,2)$
      & $55.48\omSD{0.96}$ & $54.15\omSD{0.75}$
      & $45.59\omSD{0.67}$ & $38.72\omSD{0.29}$ \\
    \omBand
                      & $k=3$    & $(4,3)$
      & $\underline{56.04}\omSD{0.75}$ & $\underline{54.98}\omSD{1.10}$
      & $\underline{47.07}\omSD{0.20}$ & $41.29\omSD{0.32}$ \\
    \omBand
                      & $k=4$    & $(4,4)$
      & $\mathbf{56.17}\omSD{0.92}$ & $\mathbf{55.63}\omSD{0.08}$
      & $\mathbf{48.41}\omSD{0.41}$ & $\underline{41.86}\omSD{0.68}$ \\
    \bottomrule
  \end{tabular}
\end{table}

\paragraph{Long-Context Performance.}
OmegaLoop's mean RULER score rises with each additional loop at all four context lengths (Table~\ref{tab:ext-long}). The gain from $k=2$ to $k=4$ grows from 0.69 percentage points at 4K to 1.48 at 8K, 2.82 at 16K, and 3.14 at 32K. At $k=4$, OmegaLoop ranks first at 4K, 8K, and 16K. At 32K, it ranks second with 41.86\%, behind CLR-loop2 at 44.63\%.

\subsection{Ablation Study of Cross-Loop State Updates}
\label{sec:ext-state}

We compare CLR with two variants derived from it, which change how the core input is formed or how the state is updated after each pass (Table~\ref{tab:loop_variants}). 

\paragraph{Training Protocol.}
All three models are trained on 100B tokens with a shared ablation recipe that differs from the main OmegaLoop run. Every sequence runs all four core passes, each with its own KV cache, and contributes two losses: the loss $\ell_{i,0}$ of the prelude readout $z^{(0)}$ with weight $1/5$ and the loss $\ell_{i,k_i}$ at its assigned depth with weight $4/5$, i.e., $\tfrac{1}{5}\ell_{i,0}+\tfrac{4}{5}\ell_{i,k_i}$. Each depth is assigned 16 of the 64 sequences in every batch (Appendix~\ref{sec:repro}). In the main OmegaLoop run (Figure~\ref{fig:quality}a and Table~\ref{tab:ext-main}), each sequence instead stops at its assigned depth $k_i$ and contributes a loss only there.

\begin{table}[!t]
  \centering
  \caption{\textbf{Validation NLL by state update at 100B tokens.} All three models use the ablation recipe described in the text. At each depth, the lowest NLL is bold and the second lowest is underlined. $\Delta\mathrm{NLL}_{1\to4}=\mathrm{NLL}_4-\mathrm{NLL}_1$.}
  \label{tab:loop_variants}
  \label{tab:ext-state}
  \omTableStyle
  \begin{tabular*}{\linewidth}{@{\extracolsep{\fill}\hspace{8pt}}lccccc@{\hspace{8pt}}}
    \toprule
    \omCol{State update} & \omCol{$k=1$} & \omCol{$k=2$} & \omCol{$k=3$} & \omCol{$k=4$} & \omCol{$\Delta\mathrm{NLL}_{1\to4}$} \\
    \midrule
    \omHead{CLR} & \underline{1.4271} & \textbf{1.3662} & \textbf{1.3507} & \textbf{1.3465} & $-0.0806$ \\
    CLR + $h^{\mathrm{in}}$ reinjection & \textbf{1.4235} & \underline{1.3681} & \underline{1.3533} & \underline{1.3492} & $-0.0743$ \\
    CLR + Gated-step update & 1.4601 & 1.4004 & 1.3854 & 1.3808 & $-0.0793$ \\
    \bottomrule
  \end{tabular*}
\end{table}

In terms of the framework in Eq.~\eqref{eq:framework}, all three models start from $s^{(0)}=h^{\mathrm{in}}$ and apply the same core $F_\theta$. They differ only in the input operator $\mathit{In}$, which forms the core input $\hat{s}^{(k)}$, and the update operator $U$, which forms the new state $s^{(k)}$.


\paragraph{CLR + $h^{\mathrm{in}}$ Reinjection.}
This variant keeps the CLR update $U$ and changes only the input operator. Before each pass, it adds the normalized prelude output to the normalized incoming state:
\begin{equation}
\hat{s}^{(k)} = N\bigl(s^{(k-1)}\bigr) + N\bigl(h^{\mathrm{in}}\bigr), \qquad
r^{(k)} = F_\theta\bigl(\hat{s}^{(k)}\bigr), \qquad
s^{(k)} = s^{(k-1)} + r^{(k)}.
\end{equation}
The prelude output thus enters the core input directly at every pass, in addition to the initial state. Each pass still adds its full output to the state with unit weight.

\paragraph{CLR + Gated-Step Update.}
This variant changes both operators. It feeds the incoming state to the core without normalization, and it replaces the unit-weight addition with a learned step from the incoming state toward the core output:
\begin{equation}
\hat{s}^{(k)} = s^{(k-1)}, \qquad
r^{(k)} = F_\theta\bigl(\hat{s}^{(k)}\bigr), \qquad
s^{(k)} = s^{(k-1)} + \beta^{(k)} \odot \bigl(r^{(k)} - s^{(k-1)}\bigr).
\end{equation}
Equivalently, $s^{(k)}=(1-\beta^{(k)})\odot s^{(k-1)}+\beta^{(k)}\odot r^{(k)}$, so the new state interpolates between the incoming state and the core output rather than accumulating core outputs. The step size varies by token and hidden dimension,
\[
\beta^{(k)} = \sigma\bigl(W_\beta \hat{s}^{(k)} + b_\beta\bigr) \odot \operatorname{softplus}(\gamma),
\]
where the sigmoid gate scales the learned base rate $\operatorname{softplus}(\gamma)$ for each hidden dimension. The parameters $W_\beta$, $b_\beta$, and $\gamma$ are shared across passes and add $H^2+2H$ parameters. 

\paragraph{Effect of the Update Rule.}
All three models improve with depth, but their ranking changes after the first loop. CLR + $h^{\mathrm{in}}$ reinjection gives the lowest NLL at $k=1$ (1.4235 vs.\ 1.4271 for CLR), whereas CLR gives the lowest NLL at $k=2,3,4$ and the largest reduction from one to four loops ($1.3465-1.4271=-0.0806$). At $k=4$, CLR reaches 1.3465, compared with 1.3492 for CLR + $h^{\mathrm{in}}$ reinjection and 1.3808 for CLR + gated-step update. Reinjecting the prelude output therefore helps the first pass but not deeper ones. CLR + gated-step update trails CLR at every depth. Because it changes both the input normalization and the residual update, this comparison does not isolate the effect of the gate. Appendix~\ref{sec:module-details} reports a 20B-token comparison with further variants, in which CLR again has the lowest NLL at two to four loops.

\subsection{Aggressive Speculative Decoding}
\label{sec:ext-spec}

ASD relies on accurate shallow loops: the shallow check at depth $d$ decides how far to draft, and only the target depth $k_\star$ decides which tokens to accept (Section~\ref{sec:speculative}). We test whether the accuracy of OmegaLoop's shallow loops translates into longer acceptance lengths and larger speedups as $k_\star$ increases.

\paragraph{Setup.}
We evaluate OmegaLoop with ASD at $k_\star=2,3,4$, using $d=1$, $M=12$, $\eta=4$, and up to four draft blocks per round (Section~\ref{sec:asd-inference}). As baselines, we also pair CLR-loop2 ($k_\star=2$) and CLR-loop4 ($k_\star=2,3,4$) with the same ASD procedure and settings. Each target is trained jointly with an MTP drafter under the training budget of Table~\ref{tab:ext-main}, at $1.014\times$ the training FLOPs of the target alone. The targets therefore differ only in how they were trained, not in the drafter or the decoding procedure. We decode greedily for 3,907 prompts from the three validation domains, generating 1,000,192 tokens in total. We report the mean number of accepted tokens per round $\tau$ and the throughput with and without speculation. Speedup is relative to the same target at the same depth without ASD. 

\begin{table}[!t]
  \centering
  \caption{\textbf{Speculative decoding across target depths.} All targets use the same ASD procedure and settings. Throughput is measured in tokens per second with speculation off and on, using greedy decoding over 1,000,192 generated tokens. $\tau$ is the mean number of accepted tokens per round, and speedup is the ratio of throughput with and without speculation. NLL is the validation NLL of the jointly trained target at depth $k_\star$.}
  \label{tab:ext-spec-speed}
  \omTableStyle
  \begin{tabular*}{\linewidth}{@{\extracolsep{\fill}\hspace{8pt}}lcccccc@{\hspace{8pt}}}
    \toprule
    \multicolumn{2}{c}{\omGroup{Target}} & \multicolumn{2}{c}{\omGroup{Throughput (tokens/s)}} & \multicolumn{3}{c}{\omGroup{Decoding results}} \\
    \cmidrule(lr){1-2}\cmidrule(lr){3-4}\cmidrule(lr){5-7}
    \omCol{Model and decoder} & \omCol{$k_\star$} & \omCol{Off} & \omCol{On} & \omCol{$\tau$} & \omCol{Speedup} & \omCol{NLL $\downarrow$} \\
    \midrule
    CLR-loop2 + ASD & 2 & 28.1 & 72.1 & 6.12 & $2.57\times$ & 1.3435 \\
    \addlinespace[2pt]
    CLR-loop4 + ASD & 2 & 28.1 & 77.6 & 5.58 & $2.76\times$ & 4.2847 \\
     & 3 & 20.2 & 55.0 & 4.65 & $2.73\times$ & 1.9422 \\
     & 4 & 15.7 & 40.7 & 4.06 & $2.60\times$ & 1.3564 \\
    \midrule
    \omHead{OmegaLoop + ASD} & 2 & 28.1 & 94.8 & 9.57 & $3.37\times$ & 1.3626 \\
     & 3 & 20.2 & 80.4 & 9.29 & $3.98\times$ & 1.3527 \\
     & 4 & 15.7 & 69.3 & 9.00 & $4.41\times$ & 1.3508 \\
    \bottomrule
  \end{tabular*}
\end{table}

\paragraph{Acceptance at Depth Two.}
At $k_\star=2$, OmegaLoop with ASD accepts 9.57 tokens per round and reaches 94.8 tokens/s ($3.37\times$, Figure~\ref{fig:quality}b). CLR-loop2 with ASD accepts 6.12 tokens per round and reaches 72.1 tokens/s ($2.57\times$). OmegaLoop thus accepts 3.45 more tokens per round ($9.57-6.12$). This gap is consistent with the accuracy of the shallow check at $d=1$: OmegaLoop's NLL at one loop is 1.4068, whereas that of CLR-loop2 is 2.6672 (Table~\ref{tab:ext-main}). CLR-loop4 with ASD reaches $2.76\times$ at $k_\star=2$, but its target NLL of 4.2847 makes its output at this depth of little practical use.

\paragraph{Comparison at Matched Architecture.}
CLR-loop4 and OmegaLoop share the same architecture, training FLOPs, drafter, and ASD settings. They differ only in how loop depths are supervised during training, and consequently in the number of training tokens (67.73B vs.\ 100B). At $k_\star=4$, OmegaLoop accepts 9.00 tokens per round versus 4.06 for CLR-loop4, and reaches 69.3 versus 40.7 tokens/s ($4.41\times$ vs.\ $2.60\times$), with a lower target NLL (1.3508 vs.\ 1.3564). As $k_\star$ rises from 2 to 4, the acceptance length of CLR-loop4 falls from 5.58 to 4.06 tokens, whereas that of OmegaLoop falls only from 9.57 to 9.00. Under the same decoding procedure, the longer acceptance lengths therefore come from Stochastic Loop Training, which keeps the shallow check accurate (NLL 1.4068 for OmegaLoop vs.\ 7.4525 for CLR-loop4 at one loop, Table~\ref{tab:ext-main}).

\paragraph{Scaling the Target Depth.}
At $k_\star=4$, the first pass checks each draft block, and the remaining three passes verify the retained tokens from up to four draft blocks together (Eq.~\eqref{eq:verify-passes}). From $k_\star=2$ to $k_\star=4$, throughput without ASD falls by 44\% (28.1 to 15.7 tokens/s), while throughput with ASD falls by only 27\% (94.8 to 69.3 tokens/s). The relative speedup therefore grows with depth, to $3.98\times$ at $k_\star=3$ and $4.41\times$ at $k_\star=4$, although absolute throughput remains highest at $k_\star=2$.

\paragraph{Target Quality with Joint Training.}
Joint drafter training leaves the target unchanged in practice. OmegaLoop's target NLL decreases from 1.3626 to 1.3527 and 1.3508 as $k_\star$ increases, and at each depth it differs by at most 0.0001 from OmegaLoop trained without the drafter (Tables~\ref{tab:ext-main} and~\ref{tab:ext-spec-speed}). This is consistent with the stop-gradient design in Section~\ref{sec:asd-training}, under which the backbone receives gradients only from $\mathcal{L}_{\mathrm{sampled}}$.

\subsection{Shift-Residual Parallel Decoding}
\label{sec:serving}
\label{sec:ext-srp}

We first test whether SRP preserves the prediction gains from additional loops, then measure its decoding latency across loop depths, batch sizes, prompt lengths, and output lengths.

\subsubsection{Prediction Quality Across Loop Depths}

We train sequential CLR, SRP, and a PLT-style input ablation separately on 100B tokens, with one seed per configuration, and evaluate each checkpoint at all four loop depths (Table~\ref{tab:srp-quality}). 

\begin{table}[!t]
  \centering
  \caption{\textbf{Validation NLL across loop depths.} All models are trained on 100B tokens. We compare sequential CLR, SRP, and a PLT-style input ablation that retains the same-position residual update. At each depth, the lowest NLL is bold and the second lowest is underlined. Differences reported in the text are computed before rounding.}
  \label{tab:srp-quality}
  \label{tab:ext-srp-quality}
  \omTableStyle
  \begin{tabular*}{\linewidth}{@{\extracolsep{\fill}\hspace{8pt}}lcccc@{\hspace{8pt}}}
    \toprule
    \omCol{Model} & \omCol{$k=1$} & \omCol{$k=2$} & \omCol{$k=3$} & \omCol{$k=4$} \\
    \midrule
    Sequential CLR & 1.4271 & \underline{1.3662} & \underline{1.3507} & \underline{1.3465} \\
    PLT-style input + CLR & \textbf{1.3914} & 1.3898 & 1.3899 & 1.3900 \\
    SRP & \underline{1.4083} & \textbf{1.3611} & \textbf{1.3476} & \textbf{1.3435} \\
    \bottomrule
  \end{tabular*}
\end{table}


\paragraph{SRP Benefits from Additional Loops.}
Validation NLL decreases with each additional loop for both SRP and sequential CLR. SRP consistently achieves lower NLL than sequential CLR across all four depths, with the largest advantage at \(k=1\) (0.0187).
From $k=1$ to $k=4$, sequential CLR reduces NLL by 0.0806, compared with 0.0648 for SRP, narrowing the gap to 0.0029. Despite the shifted cross-loop dependency, SRP retains substantial gains from iterative refinement and achieves comparable prediction quality to sequential CLR at four loops.

\paragraph{Ablation of the Shifted Input.}
We replace the SRP input in Eq.~\eqref{eq:shift} with a PLT-style sum of the token embedding and the shifted state~\citep{wu2025plt}, keeping the same-position residual in Eq.~\eqref{eq:fusion}. The PLT-style variant achieves the lowest NLL at $k=1$ (1.3914) but gains little from additional loops. From $k=1$ to $k=4$, its NLL decreases by only 0.0013, compared with 0.0648 for SRP. SRP overtakes the PLT-style variant at $k=2$ (1.3611 vs.\ 1.3898), and the gap reaches 0.0465 at $k=4$. These results suggest that the gains from additional loops depend on how the shifted input is constructed. Since this ablation changes both the current-token representation and the normalization of the two inputs, their individual contributions remain unresolved.


\subsubsection{Decoding Latency Across Loop Depths}

From two to four loops, the number of sequential Transformer layer calls per token rises from 19 to 35 for sequential CLR and stays at 11 for SRP (Section~\ref{sec:parallel-execution}). 
We benchmark the sequential CLR and SRP checkpoints from Table~\ref{tab:srp-quality} at two, three, and four loops on a single GPU using BF16, fused kernels, and CUDA graphs. For each validation domain, we use the same fixed token sequence for both models and vary the execution order across five runs. Each run reports the median latency over 64 decoding steps following eight warm-up steps. We aggregate latencies and paired speedup ratios by taking the median across runs and then across domains.

\begin{table}[!t]
  \centering
  \caption{\textbf{Decode-step latency and SRP speedup across loop depths.} We use a 4,096-token prompt and a batch size of one. Speedup is the median of paired latency ratios (sequential CLR over SRP) at each depth.}
  \label{tab:srp-schedule}
  \omTableStyle
  \begin{tabular*}{\linewidth}{@{\extracolsep{\fill}\hspace{8pt}}cccc@{\hspace{8pt}}}
    \toprule
    & \multicolumn{2}{c}{\omGroup{Latency (ms/step)}} & \\
    \cmidrule(lr){2-3}
    \omCol{Loop depth $k$} & \makebox[.16\linewidth]{\omCol{Sequential CLR}} & \makebox[.16\linewidth]{\omCol{SRP}} & \omCol{Speedup} \\
    \midrule
    2 & 4.485 & 2.781 & $1.612\times$ \\
    3 & 6.231 & 2.792 & $2.227\times$ \\
    4 & 7.974 & 2.808 & $2.837\times$ \\
    \bottomrule
  \end{tabular*}
\end{table}

\paragraph{SRP Latency Stays Nearly Constant with Depth.}
As shown in Table~\ref{tab:srp-schedule}, increasing the loop depth from two to four raises sequential CLR latency by 77.8\%, from 4.485 to 7.974\,ms per step. SRP latency increases by less than 1\%, from 2.781 to 2.808\,ms per step. SRP's speedup over sequential CLR thus grows from $1.612\times$ at two loops to $2.837\times$ at four. Four-loop SRP also reduces latency per step by 37.4\% relative to two-loop sequential CLR.

\subsubsection{Batch Size, Context Length, and End-to-End Latency}
\label{sec:srp-workloads}

We fix the depth at four loops and vary batch size, prompt length, and output length to see when SRP saves the most time (Figure~\ref{fig:serving}). We measure step latency on fixed tokens after prefill. To include the cost of prefill, we also time complete requests from prompt processing through greedy generation.

\begin{figure}[!t]
  \centering
  \includegraphics[width=\linewidth]{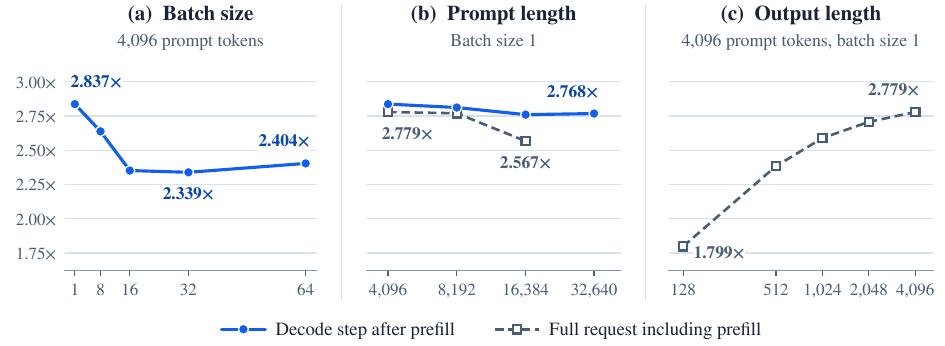}
  \caption{\textbf{SRP speedup over sequential CLR at four loops.}
  (a)~We vary the number of sequences decoded together.
  (b)~For each prompt length, circles show decode-step speedup and squares show request speedup when the output is as long as the prompt.
  (c)~We vary only the output length. (b) and (c) use logarithmic token axes and share the measurement with 4,096 input and 4,096 output tokens.}
  \label{fig:serving}
\end{figure}

\paragraph{Compared Models and Aggregation.}
We compare the sequential CLR and SRP checkpoints from Table~\ref{tab:srp-schedule}. Within each domain, we take the median of five paired step-latency ratios. For full requests, we divide the median of five sequential request times by the median of five parallel request times. We then take medians across the three domains separately for each latency and speedup, so dividing the displayed latencies can give a slightly different ratio.

\paragraph{Batch Size.}
With a 4,096-token prompt, the step speedup over sequential CLR falls from $2.837\times$ for one sequence to $2.339\times$ for 32 sequences, then rises slightly to $2.404\times$ for 64 (Figure~\ref{fig:serving}a). SRP stays above $2.3\times$ faster at every batch size, and the largest drop occurs from 8 to 16 sequences ($2.638\times$ to $2.352\times$). 
Increasing the batch size from 8 to 16 raises step latency by 4.5\% for sequential CLR and 16.1\% for SRP. 
With $B$ sequences, CLR processes $B$ inputs per core call, whereas SRP processes $4B$. Larger batches may therefore improve GPU utilization more for CLR, narrowing SRP's advantage.

\paragraph{Prompt Length.}
At batch size one, increasing the prompt length from 4,096 to 32,640 tokens raises step latency from 7.974 to 9.724\,ms for CLR and from 2.808 to 3.522\,ms for SRP. The step speedup varies less with prompt length than with batch size, staying between $2.760\times$ and $2.837\times$ (Figure~\ref{fig:serving}b). When prompt and output lengths grow together, the request speedup falls from $2.779\times$ at 4,096 tokens each to $2.567\times$ at 16,384. We omit the equal-length request at 32,640 prompt tokens because it would exceed the 32,768-token context limit. 

\paragraph{Output Length.}
To isolate the effect of output length, we fix the prompt at 4,096 tokens and the batch size at one (Figure~\ref{fig:serving}c and Table~\ref{tab:srp-requests}). Prefill runs the loops sequentially and produces the first token, and SRP parallelizes the core passes for each of the remaining $N-1$ tokens. For 128 output tokens, SRP reduces request time from 1.447 to 0.802\,s ($1.799\times$). For 4,096 output tokens, it reduces request time from 32.922 to 11.863\,s ($2.779\times$). Over this range, the share of SRP request time spent producing the first token falls from 55.3\% to 3.9\%, and the request speedup approaches the step speedup of $2.837\times$.

\begin{table}[!t]
  \centering
  \caption{\textbf{End-to-end latency with a fixed 4,096-token prompt.}
  Each request runs at batch size one and four loops. Times include prefill and greedy generation.}
  \label{tab:srp-requests}
  \omTableStyle
  \begin{tabular*}{\linewidth}{@{\extracolsep{\fill}\hspace{8pt}}lccc@{\hspace{8pt}}}
    \toprule
    \omCol{Output tokens $N$} & \omCol{CLR (s/request)} & \omCol{SRP (s/request)} & \omCol{Speedup} \\
    \midrule
    128 & \hspace{.5em}1.447 & \hspace{.5em}0.802 & $1.799\times$ \\
    512 & \hspace{.5em}4.507 & \hspace{.5em}1.882 & $2.384\times$ \\
    1,024 & \hspace{.5em}8.589 & \hspace{.5em}3.322 & $2.589\times$ \\
    2,048 & 16.754 & \hspace{.5em}6.189 & $2.707\times$ \\
    4,096 & 32.922 & 11.863 & $2.779\times$ \\
    \bottomrule
  \end{tabular*}
\end{table}

\paragraph{Effect of Prefill.}
The two length sweeps show that sequential prefill limits the end-to-end speedup. In all three equal-length settings, the request speedup is lower than the step speedup. With a fixed prompt, longer outputs spread the same prefill cost over more decoding steps and bring the request speedup closer to the step speedup.

\endgroup

\section{Related Work}
\label{sec:related}

Universal Transformers share a transition function across depth \citep{dehghani2019universal}, and looped Transformers can emulate iterative algorithms and latent reasoning \citep{giannou2023looped,saunshi2025reasoning}. Huginn and Ouro scale this idea to billion-parameter language models, iterating a shared core at test time or learning when to exit \citep{geiping2025huginn,zhu2025ouro}. Subsequent work studies scaling laws and stability \citep{prairie2026parcae}, retrofits recurrence into pretrained models \citep{mcleish2025retrofitted}, and releases open and production-scale looped models \citep{yao2026arloop,fishman2026dory}. In these models, quality typically saturates near the loop depths seen during training \citep{prairie2026parcae,zhu2025ouro,yao2026arloop}, while each additional loop lengthens decoding. We therefore review how looped LLMs are trained (Section~\ref{sec:rw-training}) and how they can be decoded efficiently (Section~\ref{sec:rw-decoding}).

\subsection{Training Looped Language Models}
\label{sec:rw-training}
Recent looped LLMs increasingly build on mixture-of-experts (MoE) backbones \citep{gao2026loopie,wang2026smelt,he2026loom,zeng2026mimimo}. How their quality scales with depth depends largely on three design choices: how the budget is allocated, how the state is updated across loops, and how loop depths are supervised.

\paragraph{Looped MoE under Matched Budgets.}
Sparse experts let a looped model retain parameter capacity while reusing computation \citep{csordas2024moeut,lee2026sparse}. Loopie repeats each layer twice and matches step time \citep{gao2026loopie}. SMELT loops the middle half of the stack twice under matched FLOPs, parameters, and KV cache, and favors a larger depth-to-width ratio \citep{wang2026smelt}. Other studies reallocate saved parameters to experts \citep{bai2026matched}, add per-loop routers to go beyond two loops \citep{he2026loom}, or separate the effect of parameter revisit from changes in network shape \citep{tian2026looptitan}. OmegaLoop compares looped variants at matched training FLOPs on one shared MoE backbone (Section~\ref{sec:baselines}) and studies how quality changes with depth within a single checkpoint.

\paragraph{Cross-Loop State Updates.}
Existing updates reinject the prelude output through a learned adapter \citep{geiping2025huginn}, a stability-constrained linear system \citep{prairie2026parcae}, or normalization \citep{fishman2026dory}; scale residuals by the loop count \citep{wang2026smelt,he2026loom}; learn gates or step sizes \citep{bai2026matched,ladhak2026elr}; condition on the loop index and budget \citep{ladhak2026elr}; or attend over earlier loop outputs \citep{yao2026arloop,zeitoun2026hyperloop,ouyang2026loopback,zhao2026loopres}. CLR (Section~\ref{sec:clr}) takes a minimal form, adding the core output to the state with unit weight and introducing the prelude output only as the initial state. Every loop thus applies the same addition, which keeps intermediate states reusable and the cross-loop path lightweight during parallel decoding.

\paragraph{Training Across Loop Depths.}
Huginn and Parcae sample the recurrence depth from Poisson-type distributions \citep{geiping2025huginn,prairie2026parcae}. Ouro supervises every step and learns an exit distribution \citep{zhu2025ouro}. ELR and Dory sample one depth per micro-batch and force a rotating subset of ranks to run a single loop \citep{ladhak2026elr,fishman2026dory}, and several methods introduce mixed depths only late in training \citep{ladhak2026elr,piterbarg2026finishing}. When only one inference depth matters, fixed-depth training can be preferable \citep{yao2026arloop}. Stochastic Loop Training (Section~\ref{sec:exit-training}) instead targets accuracy at every depth. It fixes the number of sequences per depth in each batch.

\subsection{Efficient Decoding of Looped Language Models}
\label{sec:rw-decoding}
Under standard autoregressive decoding, each loop adds a full core pass to the critical path of every token and, with per-loop caches, another set of KV entries. Prior work reduces this cost along three complementary directions: drafting tokens with shallow computation, executing loops in parallel, and sharing or compressing KV caches across loops. OmegaLoop contributes to the first two and studies the third in Appendix~\ref{sec:kvreuse}.

\paragraph{Speculative Decoding.}
Speculative decoding verifies drafted tokens with the target model and preserves its output distribution \citep{leviathan2023speculative,gloeckle2024mtp}. Self-speculation drafts with fewer physical layers \citep{elhoushi2024layerskip,zhang2024draft} or fewer loops \citep{geiping2025huginn,fishman2026dory}. LoopSpec pipelines drafts from intermediate readouts without training a drafter \citep{cho2026loopspec}, LoopFill overlaps draft trees with full-depth verification \citep{zhu2026loopfill}, and LoopMax uses shallow-depth checks to extend multi-token drafts before joint verification \citep{lu2026loopmax}. ASD trains the drafter jointly during pretraining, reads only first-pass KV entries, and verifies at a selectable depth. We further show that accurate shallow loops lengthen the accepted drafts.

\paragraph{Parallel Execution Across Loops.}
PLT shifts the cross-loop dependency back by one token so that all loops run in one forward pass \citep{wu2025plt}. \citet{ekbote2026howtoloop} recover the quality lost to the shift by keeping the current-token input and normalizing the two input streams separately, and Recurloop batches shifted passes across tokens \citep{feng2026recurloop}. SRP combines this shift with the same-position CLR residual in a prelude--core--coda MoE, keeping the number of sequential layer calls per token constant as loops are added. 

\paragraph{KV Caches Across Loops.}
Prior work keeps only the last loop's cache \citep{zhu2025ouro,ladhak2026elr,fishman2026dory}, cycles a fixed set of slots \citep{geiping2025huginn}, shares first-loop entries \citep{wu2025plt,monea2026lpt}, or compresses the cross-loop KV trajectory \citep{oneill2026lla,chen2026hla,zheng2026tala,wu2026dla,vendrell2026melt}.




\section{Conclusion}

We investigated whether loop depth can serve as a scaling axis for LLMs, one that improves accuracy with each loop while keeping decoding fast. OmegaLoop approaches this by treating the intermediate states of a looped model in two ways: as predictions that improve with each loop, and as resources that can be reused during decoding.
Two design choices make every loop effective. CLR wraps the entire shared core in a pre-norm residual connection, allowing each loop to add a refinement that the coda can read directly and later loops can build on. Stochastic Loop Training supervises every intermediate depth, ensuring that the model produces reliable predictions wherever it stops and improves with each additional loop. On a 4.8B-parameter MoE model pretrained on 100B tokens, a single checkpoint stays within 0.0029 NLL of the non-looped model at one loop, and its NLL drops steadily with each loop, from 1.4068 at one loop to 1.3508 at four.
Two decoding methods translate these states into faster inference. ASD leverages the accuracy of shallow loops. A drafter proposes blocks of tokens, and shallow loops of the backbone check each block to decide whether drafting should continue; the target depth then verifies all retained blocks in a single pass. Each round accepts about nine tokens, yielding lossless speedups of $3.37$--$4.41\times$. SRP shifts the core input by one token across loops so that all loops run in a single batched call, while CLR still accumulates their outputs at the current token. Consequently, a four-loop decoding step takes less than 1\% longer than a two-loop step.
In future work, we plan to scale OmegaLoop to substantially larger models and study how to preserve its gains in accuracy and decoding speed as the number of loops grows further.
{\footnotesize
\setlength{\bibsep}{2pt}
\bibliographystyle{colm2024_conference}
\bibliography{omegaloop}
}
\appendix

\section{OmegaLM Architecture Details}
\label{app:omegalm}

This Appendix section details the OmegaLM architecture that all models in this study (Section~\ref{sec:omegalm}). We describe how sparse attention reaches the causal prefix beyond the local window, how multi-head latent attention forms queries, keys, and values, and how each token passes through the shared and routed experts. Table~\ref{tab:omegalm} lists more detailed configuration information.

\paragraph{Sparse Attention.}
OmegaLM supports sequences of up to 32,768 tokens (32K). Figure~\ref{fig:omegalm}b shows two ways to access the causal attention. In SWA layers, each query attends to a window of recent tokens and to the first four positions, which serve as attention sinks \citep{xiao2024streamingllm}. To retrieve information from elsewhere in the prefix, layers 1, 5, 9, and 11 combine SWA with compressed sparse attention (CSA) \citep{deepseekv4}. CSA produces one entry per four-token block. It pools the current block with its predecessor, so the first entry covers four tokens and each subsequent entry covers eight. An indexer selects entries for the current query, which attends jointly to these summaries and the uncompressed local tokens.

\paragraph{Multi-Head Latent Attention.}
We use multi-head latent attention (MLA)~\citep{deepseekv2} to project the hidden state into separate low-dimensional query and joint key--value representations. In the seven SWA-only layers, separate projections map the residual stream to a 576-dimensional query representation and a 576-dimensional joint key--value representation, and the decoder expands the keys and values for each head before caching them. The 16 heads each use 32 content dimensions and 32 value dimensions. Rotary position embeddings (RoPE) act on a separate 64-dimensional component of the queries and keys, giving each query and key 96 dimensions in total.

\begin{table}[!htbp]
  \centering
  \caption{\textbf{OmegaLM configuration.} All models in this paper, including NoLoop and OmegaLoop, use this configuration. Looped models repeat layers 2--9. The embedding matrix is tied to the output projection. Active weights count every layer visit, including repeated visits to the same layer (Appendix~\ref{sec:repro}).}
  \label{tab:omegalm}
  \omTableStyle[1.18]
  \begin{tabular*}{\linewidth}{@{\extracolsep{\fill}\hspace{8pt}}llr@{\hspace{8pt}}}
    \toprule
    \omCol{Component} & \omCol{Setting} & \omCol{Parameters} \\
    \midrule
    \omGroup{Backbone} & Physical layers / residual width & 11 / 1,024 \\
             & Vocabulary size & 201,216 \\
             & Maximum sequence length & 32,768 tokens \\
    \addlinespace
    \omGroup{Attention} & CSA + SWA layers & 1, 5, 9, 11 \\
              & CSA stride / selected entries / local window & 4 / 512 / 128 \\
              & SWA window / attention sinks & 124 / 4 \\
              & MLA heads / dimensions per head & 16 / 32 \\
              & MLA latent width / RoPE width & 576 / 64 \\
    \addlinespace
    \omGroup{LatentMoE} & Router input width & 1,024 \\
              & Shared experts & 1 \\
              & Routed experts / top-$k$ per token & 832 / 10 \\
              & Shared FFN input and output width / hidden width & 1,024 / 1,216 \\
              & Routed FFN input and output width / hidden width & 320 / 512 \\
    \addlinespace
    \omGroup{Parameters} & Active per token, one / two passes & 0.355B / 0.463B \\
               & Total & 4.80B   \\
    \bottomrule
  \end{tabular*}
\end{table}

\begin{figure}[!htbp]
  \centering
  \includegraphics[width=.56\linewidth]{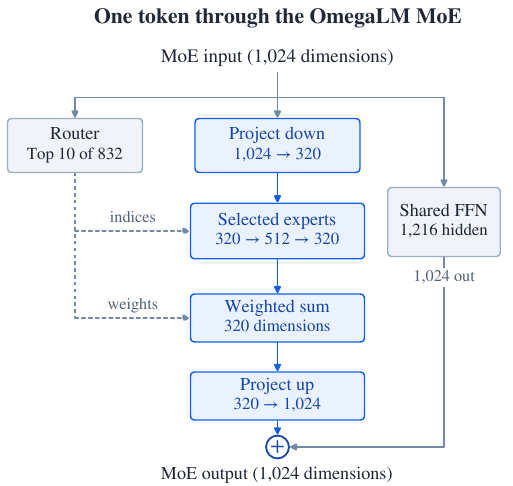}
  \caption{\textbf{Expert routing in OmegaLM.} The router selects experts using the full 1,024-dimensional input. Only the routed branch projects the token into the 320-dimensional expert latent space. Dashed arrows carry routing decisions and weights.}
  \label{fig:width-allocation}
\end{figure}

\begin{samepage}
\paragraph{Shared and Routed Experts.}
Every layer uses a mixture-of-experts (MoE) feed-forward network. Figure~\ref{fig:width-allocation} follows a token through its two branches. One shared expert processes every token at the full residual width, with a hidden width of 1,216. In parallel, a router reads the same 1,024 dimensions and selects 10 of 832 experts. Following LatentMoE \citep{elango2026latentmoe}, we project the token into a separate 320-dimensional space for the routed experts. This projection is separate from those used in MLA. Each selected expert implements a SwiGLU feed-forward network with two $320 \times 512$ projections (gate and up) and one $512 \times 320$ projection (down). We weight the expert outputs by their routing scores, sum them in the latent space, and project the result back to 1,024 dimensions before adding the shared expert's output.\par
\end{samepage}

\section{Cross-Loop KV Cache Reuse}
\label{sec:kvreuse}

This appendix section describes cross-loop key--value (CLKV) cache reuse, an optional extension that reduces KV storage in the CSA layers of the shared core. We explain the mechanism, calculate the resulting storage, and compare CLKV reuse with OmegaLoop, which keeps independent per-pass caches, in a continuation experiment.

Successive passes through the same attention layer share weights but produce different keys and values. Storing a separate KV cache for every pass therefore makes memory grow with loop depth. We study \textbf{CLKV reuse} independently of other setting of OmegaLoop. In each CSA layer of the shared core, the four passes form two pairs. The first and third passes store their compressed histories, and the second and fourth passes read the history of the preceding pass while keeping their own exact local windows.

\begin{figure}[!htbp]
  \centering
  \includegraphics[width=\linewidth]{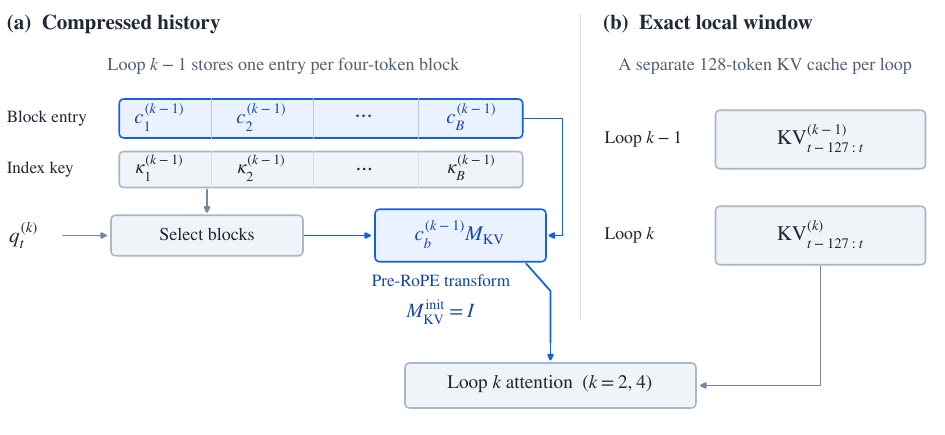}
  \caption{\textbf{What crosses the loop boundary in one CSA layer.} Pass $k-1$ writes compressed entries and their index keys. Pass $k\in\{2,4\}$ selects blocks with its own query and transforms the selected entries before rotary position encoding. It keeps its own exact KV window for recent tokens.}
  \label{fig:cache-reuse}
\end{figure}

\paragraph{Sharing Compressed History.}
Each CSA layer combines an exact 128-token window with a compressed history (Appendix~\ref{app:omegalm}). The compressor pools each four-token block $b$ with block $b-1$ when available, so successive entries overlap by four tokens. As Figure~\ref{fig:cache-reuse} shows, pass $k-1$ stores the entries $c_b^{(k-1)}$ together with their index keys. At pass $k\in\{2,4\}$, the indexer scores these keys with the current query and selects up to 512 eligible blocks. For each selected block, the layer computes
\begin{equation}
    \hat c_b^{(k)}=c_b^{(k-1)}M_{\mathrm{KV}}
    \label{eq:kv-reuse}
\end{equation}
before applying rotary position encoding. The trainable matrix $M_{\mathrm{KV}}$ is initialized to the identity and applied on demand, so no second copy of the compressed entries or their index keys is stored. The SWA-only layers keep independent caches at every pass, and the prelude and coda run once.

\begin{samepage}
\paragraph{Cache Storage Calculation.}
For one bfloat16 sequence of 32,768 tokens, a CSA layer holds $32{,}768/4=8{,}192$ compressed entries. Each entry stores 128 elements for its shared key--value representation and 64 for its index key, so at two bytes per element the compressed history occupies exactly 3\,MiB. The local CSA window adds 0.03125\,MiB. Each SWA-only layer needs 0.5\,MiB for its 128 cached positions (124 window tokens and 4 sinks) and 16 heads, with 96 key and 32 value elements per head. At target depth $k_\star$, the model makes $6k_\star+1$ SWA-only layer calls and $2k_\star+2$ CSA layer calls. In MiB, the cache footprints with independent caches and with CLKV reuse are
\begin{align*}
 M_{\mathrm{per\ loop}} &= 0.5(6k_\star+1) + 3.03125(2k_\star+2),\\
 M_{\mathrm{reuse}} &= M_{\mathrm{per\ loop}} - 6\lfloor k_\star/2\rfloor.
\end{align*}
Only layers 5 and 9 are CSA layers inside the shared core, so each reading pass saves $2\times3=6$\,MiB. Table~\ref{tab:clkv-storage} gives the resulting storage at two and four loops. At the default depth of four loops, CLKV reuse reduces KV storage by 28.0\% ($12/42.81$).
\end{samepage}

\begin{table}[!htbp]
  \centering
  \caption{\textbf{Theoretical KV cache storage for one 32K-token sequence.} Each row compares the two cache policies at the same loop depth. Reductions are relative to independent per-pass caches.}
  \label{tab:clkv-storage}
  \omTableStyle
  \begin{tabular*}{\linewidth}{@{\extracolsep{\fill}\hspace{8pt}}cccc@{\hspace{8pt}}}
    \toprule
    \omCol{Loops $K$} & \omCol{Independent caches (MiB)} & \omCol{CLKV reuse (MiB)} & \omCol{Reduction} \\
    \midrule
    2 & 24.69 & 18.69 & 24.3\% \\
    4 & 42.81 & 30.81 & 28.0\% \\
    \bottomrule
  \end{tabular*}
\end{table}

\paragraph{Continuation Experiment.}
Starting from the 80B-token OmegaLoop checkpoint, we enable CLKV reuse and train for the remaining 20B tokens with the same schedule as OmegaLoop. Relative to OmegaLoop, CLKV reuse raises validation NLL by 0.0723, 0.0239, 0.0034, and 0.0003 at one, two, three, and four loops, respectively. The cost of reuse thus shrinks with depth and is nearly negligible at the default depth of four loops.



\section{Variants of Cross-Loop State Updates}
\label{sec:module-details}

This appendix section complements the 100B-token ablation in Section~\ref{sec:ext-state} with a broader comparison of cross-loop state updates. We train each variant separately on the OmegaLoop backbone for 20B tokens and evaluate it at one to four loops on the same validation set (Table~\ref{tab:state-updates}).

\paragraph{Variants.}
CLR adds the core output to the state with unit weight (Eq.~\eqref{eq:clr}). The gated delta variants reinject the prelude output and take a learned step toward the core output. The post-normalized variant applies normalization after adding the core output to the state. The learned-step variant scales the core output by a learned step before adding it. The fixed two-loop baseline is trained and evaluated only at two loops. Besides the update rule, the runs also differ in input injection and supervision, so this comparison does not isolate the update rule alone.

\begin{table}[h]
\centering
\caption{\textbf{Validation NLL by state update after 20B training tokens.} Each row is a separately trained model on the OmegaLoop backbone. In each column, the lowest NLL is bold and the second lowest is underlined.}
\label{tab:state-updates}
\omTableStyle
\begin{tabular*}{\linewidth}{@{\extracolsep{\fill}\hspace{8pt}}lcccc@{\hspace{8pt}}}
\toprule
\omCol{Update and supervision} & \omCol{$k=1$} & \omCol{$k=2$} & \omCol{$k=3$} & \omCol{$k=4$} \\
\midrule
Fixed two-loop baseline & \textemdash & 1.7010 & \textemdash & \textemdash \\
Gated delta, sampled depth & 1.7121 & \underline{1.6503} & 1.6403 & 1.6385 \\
Gated delta, with prelude supervision & \textbf{1.7025} & 1.6512 & 1.6407 & 1.6383 \\
Post-normalized sum & 1.7295 & 1.6717 & 1.6625 & 1.6625 \\
Learned residual step & 1.7138 & 1.6534 & \underline{1.6393} & \underline{1.6348} \\
CLR & \underline{1.7106} & \textbf{1.6455} & \textbf{1.6313} & \textbf{1.6279} \\
\bottomrule
\end{tabular*}
\end{table}

\paragraph{Results.}
As in the 100B-token ablation, the best update at one loop is not the best at greater depths. The gated delta variant with prelude supervision has the lowest NLL at $k=1$ (1.7025 vs.\ 1.7106 for CLR), whereas CLR has the lowest NLL at $k=2,3,4$ (1.6455, 1.6313, and 1.6279). The post-normalized variant stops improving after three loops (1.6625 at both $k=3$ and $k=4$).


\section{Training Configuration and Validation Readout}
\label{sec:repro}

This appendix describes the optimization settings shared by all models in Section~\ref{sec:quality}, the depth assignments used by Stochastic Loop Training and by the state-update ablation, how we compute validation NLL at each loop depth, and how we count active weights. Appendix~\ref{app:omegalm} describes the model architecture.

\paragraph{Optimization.}
We train with 32 data-parallel ranks in bfloat16, using AdamW with coefficients $(0.9,0.95)$, weight decay 0.1, and gradient clipping at norm 1.0. Each update uses 64 packed sequences of 32,768 tokens, which the data loader samples without replacement from the training mixture. The language-modeling loss is combined with auxiliary losses for expert routing and the CSA indexer. The learning rate rises to $2\times10^{-4}$ over 400 steps, stays at its peak, and then follows a cosine decay over the final 4,768 steps. For a 100B-token run, we evaluate the annealed checkpoint at step 47,684 (100,000,595,968 tokens).

\paragraph{Depth Assignment.}
In the main OmegaLoop run, Stochastic Loop Training assigns 28, 16, 12, and 8 of the 64 sequences in each batch to depths one through four and reshuffles the assignments at every step (Section~\ref{sec:exit-training}). The state-update ablation in Section~\ref{sec:ext-state} instead assigns 16 sequences to each depth. In that recipe, every sequence runs all four core passes and contributes the loss $\tfrac{1}{5}\ell_{i,0}+\tfrac{4}{5}\ell_{i,k_i}$, where $\ell_{i,0}$ is the loss of the prelude readout $z^{(0)}$.

\paragraph{Evaluation at Each Loop Depth.}
We evaluate each checkpoint on the same validation set at every depth $k\leq K$. At depth $k$, we run the prelude once, the shared core $k$ times, and the shared readout $O$ once. We compute validation NLL by summing the negative log-likelihoods of all valid target tokens, including those in the final partial window, and dividing by the number of valid targets.

\paragraph{Counting Active Weights.}
The OmegaLoop backbone has 4,799,358,400 distinct trainable parameters, including the tied embedding. For one readout at depth $k=1,2,3,4$, the active matrix weights are 0.355B, 0.463B, 0.571B, and 0.679B, respectively. This count includes the selected routed experts, the shared expert, and one vocabulary projection, and it counts a weight again each time a layer is revisited. It does not capture attention over the prefix, normalization, or memory movement.


\section{Validation NLL During Training}
\label{app:depth-trajectory}

This appendix reports the per-depth validation NLL behind Figure~\ref{fig:loop-depth-gaps}a for CLR-loop2 and OmegaLoop at ten training checkpoints (Table~\ref{tab:ext-trajectory}). At 10B and 20B training tokens, OmegaLoop achieves its lowest NLL after three loops. From 30B tokens onward, each additional loop lowers NLL at every checkpoint. At 100B tokens, the second loop reduces NLL by 1.3239 for CLR-loop2 ($2.6672-1.3433$) and by 0.0441 for OmegaLoop ($1.4068-1.3627$).

\begin{table}[!t]
  \centering
  \caption{\textbf{Validation NLL for CLR-loop2 and OmegaLoop during training.} $G_{1\to2}=\mathrm{NLL}_1-\mathrm{NLL}_2$ is the gain from the second loop. We use the nearest stable checkpoint at each 10B interval and the final annealed checkpoint at 100B.}
  \label{tab:ext-trajectory}
  \omTableStyle[1.20]
  \begin{tabular*}{\linewidth}{@{\extracolsep{\fill}\hspace{8pt}}lccccccc@{\hspace{8pt}}}
    \toprule
    & \multicolumn{3}{c}{\omGroup{CLR-loop2}} & \multicolumn{4}{c}{\omGroup{OmegaLoop}} \\
    \cmidrule(lr){2-4}\cmidrule(lr){5-8}
    \omCol{Tokens} & \omCol{$k=1$} & \omCol{$k=2$} & \omCol{$G_{1\to2}$} & \omCol{$k=1$} & \omCol{$k=2$} & \omCol{$k=3$} & \omCol{$k=4$} \\
    \midrule
    10B & 8.3540 & 1.8703 & 6.4837 & 1.9772 & 1.9121 & 1.9021 & 1.9033 \\
    20B & 6.3744 & 1.6831 & 4.6913 & 1.7617 & 1.7085 & 1.6982 & 1.6983 \\
    30B & 4.2224 & 1.5827 & 2.6397 & 1.6597 & 1.6079 & 1.5976 & 1.5966 \\
    40B & 3.4964 & 1.5286 & 1.9678 & 1.6054 & 1.5566 & 1.5461 & 1.5450 \\
    50B & 3.1675 & 1.4917 & 1.6758 & 1.5616 & 1.5129 & 1.5024 & 1.5011 \\
    60B & 2.9070 & 1.4691 & 1.4379 & 1.5326 & 1.4857 & 1.4755 & 1.4744 \\
    70B & 2.7195 & 1.4399 & 1.2796 & 1.5044 & 1.4562 & 1.4458 & 1.4445 \\
    80B & 2.6317 & 1.4230 & 1.2087 & 1.4896 & 1.4417 & 1.4315 & 1.4300 \\
    90B & 2.6656 & 1.4092 & 1.2564 & 1.4761 & 1.4278 & 1.4175 & 1.4160 \\
    \midrule
    \omBand
    100B & 2.6672 & 1.3433 & 1.3239 & 1.4068 & 1.3627 & 1.3527 & 1.3508 \\
    \bottomrule
  \end{tabular*}
\end{table}

\end{document}